\documentclass[10pt,twocolumn,letterpaper]{article}

\PassOptionsToPackage{table}{xcolor}   % \rowcolor in tables
\usepackage[pagenumbers]{cvpr} % To force page numbers, e.g. for an arXiv version

\usepackage{multirow}
\usepackage{xspace}
\usepackage{array}
\usepackage{tikz}
\usepackage{pgfplots}
\pgfplotsset{compat=1.18}
\usepgfplotslibrary{groupplots}
\usetikzlibrary{calc}

\definecolor{appleblue}{RGB}{80,122,255}
\definecolor{applepink}{RGB}{217,127,174}
\definecolor{appleteal}{RGB}{85,163,152}
\definecolor{applepurple}{RGB}{138,107,221}
\definecolor{applemustard}{RGB}{234,179,77}
\definecolor{appleorange}{RGB}{255,127,80}
\definecolor{applegreen}{RGB}{52,199,89}
\definecolor{appleyellow}{RGB}{255,204,0}
\definecolor{applered}{RGB}{255,59,48}     % 2026-11-01: added to the palette (Bill); used for failures / negative differences
\colorlet{oursrow}{appleteal!20}      % background of our rows in tables
\colorlet{tesseracol}{applemustard}   % one colour per foundation model, for figures
\colorlet{copfmcol}{appleblue}
\colorlet{dinocol}{applepurple}

\newcommand{\ours}{MoEarths\xspace}
\newcommand{\tessera}{TESSERA\xspace}
\newcommand{\copfm}{Copernicus-FM\xspace}
\newcommand{\dino}{DINOv3\xspace}
\newcommand{\ci}[2]{#1\textsubscript{$\pm$#2}}   % value with std as subscript
\DeclareMathOperator*{\argmax}{arg\,max}

\newcommand{\topk}{\operatorname{Top}\text{-}k}

\pgfplotsset{
  discard if not/.style 2 args={x filter/.append code={\edef\tempa{\thisrow{#1}}\edef\tempb{#2}\ifx\tempa\tempb\else\fi}},
  moe axis/.style={
    tick label style={font=\scriptsize}, label style={font=\scriptsize}, title style={font=\scriptsize, yshift=-3pt},
    legend style={font=\scriptsize, draw=none, fill=none, inner sep=1pt, row sep=-2pt},
    axis line style={black!50}, tick style={black!50}, tick align=outside, ytick pos=left, xtick pos=bottom,
    axis x line*=bottom, axis y line*=left, every axis plot/.append style={line width=0.7pt}, unbounded coords=jump},
  tessera/.style={color=tesseracol, mark=*, mark size=1.3pt},
  copfm/.style={color=copfmcol, mark=square*, mark size=1.2pt},
  dino/.style={color=dinocol, mark=triangle*, mark size=1.6pt},
  dsK/.style={color=applepink, mark=*, mark size=1.3pt},
  dsB/.style={color=appleorange, mark=square*, mark size=1.2pt},
  dsF/.style={color=applegreen, mark=triangle*, mark size=1.6pt},
  dsD/.style={color=applemustard, mark=diamond*, mark size=1.6pt},
  dsP/.style={color=appleblue, mark=pentagon*, mark size=1.4pt},
  rgreedy/.style={color=appleteal, mark=*, mark size=1.3pt, line width=1pt},
  rtopk/.style={color=appleblue, mark=square*, mark size=1.1pt},
  rmedoids/.style={color=applepink, mark=triangle*, mark size=1.5pt},
  rlogme/.style={color=applemustard, mark=diamond*, mark size=1.5pt},
  rrouter/.style={color=applepurple, mark=pentagon*, mark size=1.4pt},
  rrandom/.style={color=applered, mark=x, mark size=1.6pt, dashed},
  rsingle/.style={color=black!70, dashed, line width=0.6pt, mark=none},
  logme/.style={color=appleteal, mark=*, mark size=1.3pt},
  hscore/.style={color=appleblue, mark=square*, mark size=1.2pt},
  knn/.style={color=applepurple, mark=triangle*, mark size=1.6pt},
  transrate/.style={color=applered, mark=diamond*, mark size=1.5pt, dashed},
}
\definecolor{cvprblue}{rgb}{0.21,0.49,0.74}
\usepackage[pagebackref,breaklinks,colorlinks,allcolors=cvprblue]{hyperref}

\usepackage{xcolor}
\providecommand{\gain}[1]{{\scriptsize\textcolor{green!50!black}{#1}}}
\providecommand{\loss}[1]{{\scriptsize\textcolor{red!70!black}{#1}}}

\def\confName{CVPR}
\def\confYear{2027}

\title{Mixture of Earths: \\ A Layer-Selection Framework for Fusing Geospatial Foundation Models}

\author{%
  Georgios Athanasiou$^{1*}$ \quad Carmen Oliver Huidobro$^{2*}$ \quad Christian Lange$^{3}$
  \\ Choukouriyah Arinloye$^{4}$ \quad Ioannis Papoutsis$^{1}$ \quad Oscar J Pellicier$^{2}$\\
  Gustau Camps-Valls$^{2}$ \quad Shruti Nath$^{5}$ \quad Nikolaos Ioannis Bountos$^{6}$ \quad Kai-Hendrik Cohrs$^{2}$\\[6pt]
  {\small $^1$National Technical University of Athens \quad $^2$Universitat de València}\\
  {\small $^3$University of Edinburgh \quad $^4$AIMS Research and Innovation Centre}\\
  {\small$^5$University of Oxford \quad $^6$European Space Agency}\\
  {\small $^*$Equal contribution}
}

\begin{document}

\twocolumn[{%
\renewcommand\twocolumn[1][]{#1}%
\maketitle
\begin{center}
  \centering
  \includegraphics[width=\textwidth]{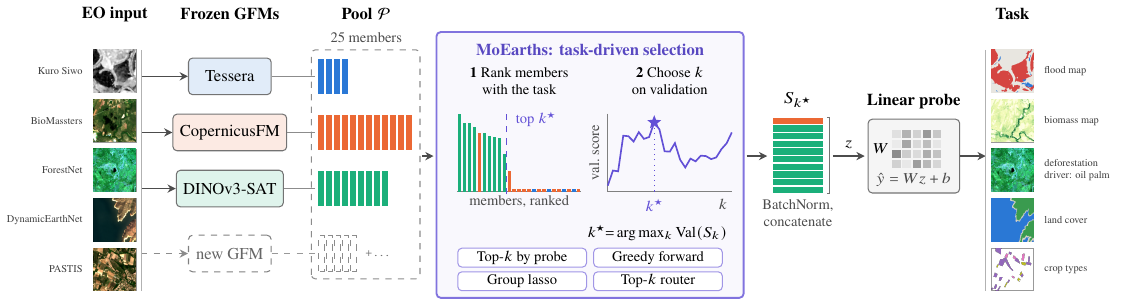}
  \captionof{figure}{\textbf{Mixture of Earths.} The cached layers of three frozen GFMs (colours) form one pool $\mathcal{P}$ of 25 members; a new GFM only adds members (dashed). MoEarths lets the downstream task decide which members to fuse and how many. (1) A task-driven rule ranks the members with the task's labels, and $S_k$ denotes its $k$ top-ranked members. (2) The number kept is chosen on validation, $k^\star=\arg\max_k \mathrm{Val}(S_k)$ (star). The four instances (bottom) differ only in how they propose $S_k$ the members. The members of $S_{k^\star}$ are normalized with a BatchNorm and concatenated into $z$, which a linear probe maps to the prediction $\hat y = Wz+b$. Panels (1) and (2) show one instance, the top-$k$ router, on DynamicEarthNet: the gate share of each member, sorted, and the validation score over $k$. Inputs and labels are real samples of the five tasks.}
  \label{fig:overview}
\end{center}%
}]

\begin{abstract}
Geospatial foundation models (GFMs) capture different aspects of Earth observation data, yet fusing them is fragile: a poorly chosen strategy can perform worse than a single model. We treat every layer of every frozen GFM as one pool of candidate members and propose Mixture of Earths (MoEarths), a framework in which the downstream task decides which members to fuse and how many, by ranking members with the task’s labels and choosing their number on validation. We compare its task-driven instances with fixed fusion and with selection by predefined rules or representation similarity, on Tessera, CopernicusFM and DINOv3-SAT, five GEO-Bench-2 tasks and a linear probe. The only family whose methods is not outperformed beyond seed noise by any single-model or concatenation baseline is the task-driven selection. Its best instance, a top-$k$ router with learned gates, improves on it by up to 7.6 mIoU over the best single layer chosen on validation, matches or exceeds every single-model and concatenation baseline on all five tasks, and keeps only the dominant model when one suffices.
\end{abstract}
% \input{sec/intro}      % v1 (workshop numbers)
% \input{sec/intro_v2}   % v2
% \input{sec/intro_v3}   % v3
% v3 (2026-11-01): style pass for Bill. v2 = sec/intro_v2.tex, kept.
\section{Introduction}
\label{sec:intro}

%\begin{figure*}[h!]
%\centering
%\includegraphics[width=\textwidth]{figures/pipeline_moearths.pdf}
%\caption{\textbf{Mixture of Earths.} The cached layers of three frozen GFMs (colours) form one pool $\mathcal{P}$ of 25 members; a new GFM only adds members (dashed). MoEarths lets the downstream task decide which members to fuse and how many. (1) A task-driven rule ranks the members with the task's labels, and $S_k$ denotes its $k$ top-ranked members. (2) The number kept is chosen on validation, $k^\star=\arg\max_k \mathrm{Val}(S_k)$ (star). The four instances (bottom) differ only in how they rank the members. The members of $S_{k^\star}$ are normalized with a BatchNorm and concatenated into $z$, which a linear probe maps to the prediction $\hat y = Wz+b$. Panels (1) and (2) show one instance, the top-$k$ router, on DynamicEarthNet: the gate share of each member, sorted, and the validation score over $k$. Inputs and labels are real samples of the five tasks.}
%\label{fig:overview}
%\end{figure*}

Earth observation (EO) increasingly relies on geospatial foundation models (GFMs), pretrained on large satellite archives and released as frozen weights or embeddings for downstream use~\cite{feng2026tesseratemporalembeddingssurface,jakubik2025terramind,szwarcman2025prithvi,wang2025unifiedcopernicusfoundationmodel,zhu2026foundations}. Yet no single GFM serves all tasks: benchmarks with frozen and fine-tuned encoders find that the best model changes from one task to the next~\cite{marsocci2025pangaeaglobalinclusivebenchmark,simumba2026geobench}.

Combining frozen GFMs promises to leverage their distinct strengths. We focus on the following three: \copfm~\cite{wang2025unifiedcopernicusfoundationmodel}, which unifies many sensors in one encoder, \tessera~\cite{feng2026tesseratemporalembeddingssurface}, which models pixel-level annual time series, and \dino~\cite{simeoni2025dinov3}, which transfers large-scale vision pretraining to high-resolution imagery. Prior work fuses embeddings of frozen GFMs either across models~\cite{adorni2026eos,vanderplas2026bettertogether} or across the layers of a single model~\cite{lee2026beyond}, and feature-level composition can match larger single models~\cite{chuc2025scalable}. However, the gains remain fragile: they depend on the task and can even turn negative~\cite{vanderplas2026bettertogether}.

Two key challenges underlie this fragility: (i) \emph{which} representations to combine, since useful information is spread across both models and layers in a task-dependent way~\cite{bolya2025perception,romero2026layerwise}, and (ii) \emph{how many}, since adding members can bring redundant or weak features that hurt the fused predictor. %While a larger pool holds more complementary information, the right subset differs from task to task, and rules fixed in advance cannot anticipate it.

We address these challenges by casting fusion as selection from a single pool: every layer of every GFM becomes a candidate member, so fusing across models and fusing across layers become two special cases of one problem. We aim to exploit the complementary strengths of existing GFMs without retraining any of them. We propose Mixture of Earths (MoEarths), a task-driven selection framework in which the downstream task itself decides which layers to fuse and how many: layers are ranked by their contribution to the task, and the number kept is chosen on held-out validation data. Inspired by ensemble selection from model libraries~\cite{caruana2004ensemble} and sparse top-$k$ routing~\cite{shazeer2017}, we study four instances, which differ only in how they rank the layers, from established selection rules to a top-$k$ router with learned gates, which gives the largest and most consistent gains. Unlike prior work that fixes the fusion by design~\cite{adorni2026eos,vanderplas2026bettertogether} or selects layers with task-agnostic criteria such as representation similarity~\cite{kornblith2019similarity} or transferability estimates~\cite{you2021logme}, our framework lets the task's own labels guide the selection, as shown in \cref{fig:overview}. 

This design is enabled by the strong, general-purpose features of modern GFMs pretrained at large scale~\cite{jakubik2025terramind,wang2025unifiedcopernicusfoundationmodel,zhu2026foundations}. These features allow us to keep the backbones frozen and instead steer predictions by training only a linear probe on the selected members, the standard frozen-encoder protocol of EO benchmarks~\cite{marsocci2025pangaeaglobalinclusivebenchmark,simumba2026geobench}. MoEarths needs only cached features, so any open-weight GFM can join the pool.

Our experiments handle diverse EO settings: segmentation, regression, and classification, SAR and multispectral inputs, and single dates and time series, which we cover with three GFMs on five GEO-Bench-2 tasks. In summary, our contributions are:
\begin{itemize} 
\item We formulate the fusion of GFMs as intra- and inter-model feature selection. We take this formulation and do a systematic comparison of 11 selection rules and 8 fixed fusion recipes for this problem. %We formulate the fusion of frozen GFMs as selection from a single pool of (model, layer) members, unifying fusion across models and across layers. 
\item We show that no fixed, criterion-based or similarity-based rule is reliable across tasks.
\item We introduce MoEarths, a task-driven feature selection framework.  
Across five tasks, it matches or outperforms the best single-model layer in our benchmark. Moreover, its strongest instances, top-k router with $k$ chosen on validation and the top-k by probe, also match or exceed every single-model and concatenation baseline on all five tasks.
%\item MoEarths makes fusion gains reliable: it is the only family that matches or exceeds the best single layer on every task, improving on four of five and matching it on ForestNet. 
%\item We show that combining frozen GFMs is unreliable when the layers are chosen by task-agnostic criteria. Selection by representation similarity, effective rank, or transferability estimates, as well as learned fusion, wins on some tasks and loses to a single model on others, so the gain from fusion depends on the task rather than on the method.
%\item The selections show where the useful information lies: The best single layer is an intermediate one on four of five tasks, not the last. When one GFM dominates a task, as \tessera on PASTIS, task-driven rules keep almost only its layers, and they are the only methods that improve on the best single layer there.
\end{itemize} 
% \input{sec/related}      % v1 (workshop numbers)
% \input{sec/related_v2}   % v2
% \input{sec/related_v3}
% v4 (2026-11-14): rewritten to the agreed structure (define, lines of work, However, closest works). v3 kept.
\section{Related Work}
\label{sec:related}

\textbf{Geospatial foundation models.}
GFMs are a current trend in EO~\cite{zhu2026foundations}. Early efforts such as Clay~\cite{clayWebsite}, SSL4EO-S12~\cite{wang2023ssl4eo}, and Scale-MAE~\cite{reed2023scale} established self-supervised pretraining on EO data; more recent models push toward richer multimodal and multitemporal representations, including TerraMind~\cite{jakubik2025terramind}, SkySense~\cite{guo2024skysense}, Prithvi-EO-2.0~\cite{szwarcman2025prithvi}, and \tessera~\cite{feng2026tesseratemporalembeddingssurface}. 

Benchmarks such as PANGAEA~\cite{marsocci2025pangaeaglobalinclusivebenchmark} and GEO-Bench-2~\cite{simumba2026geobench} evaluate them with frozen and fine-tuned encoders and find that no model dominates across all tasks. Layer-wise probing of GFMs shows that intermediate blocks usually read better than the last layer, and that the depth at which features peak differs from model to model~\cite{romero2026layerwise}, in line with findings on general vision encoders~\cite{bolya2025perception}; this motivates the (model, layer) pair as our unit of selection.

%GFMs range from early self-supervised models~\cite{clayWebsite,reed2023scale,wang2023ssl4eo} to models that accept multiple modalities~\cite{guo2024skysense,jakubik2025terramind,wang2025unifiedcopernicusfoundationmodel} or time series~\cite{feng2026tesseratemporalembeddingssurface,szwarcman2025prithvi}. Standard benchmarks compare them across segmentation, regression and classification tasks~\cite{marsocci2025pangaeaglobalinclusivebenchmark,simumba2026geobench}. Layer-wise probing further shows that intermediate blocks often transfer better than the last one, with a depth profile specific to each model~\cite{bolya2025perception,romero2026layerwise}. However, these studies evaluate one model, or one layer of one model, at a time, whereas we combine layers across several models.

\textbf{Combining GFMs in EO.}
Pretrained models can be combined at three levels. At the output level, ensembles average predictions~\cite{Samie_2026} and model soups average weights~\cite{wortsman2022modelsoupsaveragingweights}, which requires models that share one architecture. 

At the representation level, a head is trained on features from several models~\cite{chuc2025scalable,vanderplas2026bettertogether}, or many models are distilled into a single encoder~\cite{ouaknine2026towards}. Inside a single model, mixtures of experts~\cite{bi2025ringmoe,dryden2022spatial} or fusion of intermediate layers~\cite{lee2026beyond} exploit its internal representations. However, none of these compares fusion and selection rules over a common pool of members under one protocol. 

Closest to ours, van der Plas~\etal~\cite{vanderplas2026bettertogether} concatenate off-the-shelf embeddings of whole models, while we also draw on intermediate layers, let the task choose the members, and include their concatenation as a baseline. EoS-FM~\cite{adorni2026eos} routes frozen specialists into a trained generalist extractor, while we add no trainable component beyond the task head. Lee~\etal~\cite{lee2026beyond} fuse the intermediate and final layers of one model, while our pool spans several GFMs.

\textbf{Mixing frozen vision encoders.}
Outside EO, multimodal language models routinely combine frozen vision encoders. Studies of this design space find several key points. Plain channel concatenation performs about as well as elaborate mixing~\cite{shi2024eagle}. It helps mainly for complementary pairs~\cite{karamcheti2024prismatic}, and further encoders bring sub-point gains~\cite{tong2024cambrian}. One encoder usually dominates, and pairing it with a single complementary encoder matches the full pool~\cite{ding2026beyond,wang2026redundancy}. Routing over encoders per sample is motivated by cost~\cite{zong2024mova}, and in sparse models, fixed or random routing matches learned routers~\cite{roller2021hash,zuo2022thor}. 

However, these findings come from RGB encoders feeding a language model, and whether they hold for GFMs that differ in sensors, resolution, and time has not been tested systematically. Our concatenation baselines test them in EO. Our router adopts the sparse gating of mixtures of experts~\cite{shazeer2017} but keeps one set of layers per task rather than routing each sample separately.

\textbf{Selecting members.}
Selection rules range from task-agnostic to task-driven. Transferability scores rank pretrained models from their features and the target labels without training a probe: H-score~\cite{bao2019hscore}, LogME~\cite{you2021logme}, which also covers regression, and TransRate~\cite{huang2022transrate}, proposed for layer selection. A $k$-NN probe is a strong, cheap alternative~\cite{sorkhei2025knn}, and such scores extend to ensembles for dense prediction~\cite{agostinelli2022transferability}. Representation similarity, such as centered kernel alignment (CKA)~\cite{kornblith2019similarity}, identifies redundant members but not useful ones. Task-driven rules use the downstream objective directly: greedy forward selection builds an ensemble on validation~\cite{caruana2004ensemble}, and group lasso keeps the groups of features that survive a sparsity penalty~\cite{yuan2006model}. 

However, transferability and similarity score members in isolation or by their redundancy, never by what they add to the fused predictor. MoEarths applies task-driven rules to one pool spanning models and layers, and we compare them with transferability- and similarity-based selection on the same pool.
\section{Methods}
\label{sec:method}

\subsection{Problem formulation}
\label{sec:formulation}

Given an input $x$ and $M$ frozen GFMs $\Phi_1,\dots,\Phi_M$, we aim to combine the representations of their layers into a single representation for a downstream task.
Each cached layer of each model yields a feature map $F_i(x)\in\mathbb{R}^{h\times w\times d_i}$, where $h\times w$ is the spatial grid of tokens and $d_i$ is the number of channels of the layer; we call it a \emph{member}. All members share the same grid: the ViT-based models produce one token per $16{\times}16$ pixel patch, and TESSERA, which outputs one vector per pixel, is averaged over $16{\times}16$ blocks (Supp. \ref{sec:supp_extraction}), so $h$ and $w$ equal the image height and width divided by 16 for every member. The members of all models form the \emph{pool} $\mathcal{P}=\{F_1,\dots,F_N\}$, and any subset $S\subseteq\{1,\dots,N\}$ of size $k=|S|$ defines a \emph{combination}, with $1\le k\le N$. The backbones remain frozen, and the combination is read by a linear head only, so that differences between combinations come from the features they provide rather than from a more expressive head. The head's width grows with $d_S$, we return to this in Sec. \ref{sec:results}.

We consider the following settings: (i) \emph{one model, last layer}: $S$ holds the last cached layer of a single model; (ii) \emph{one model, any layers}: $S$ holds one or more layers of a single model; (iii) \emph{several models, last layers}: $S$ holds the last layer of each model; (iv) \emph{several models, any layers}: $S$ may hold any members of the pool. In contrast to (i), which uses a single model as released, settings (ii)--(iv) combine members, and our goal is to find, in setting (iv), a combination that improves over the best single member, with every choice made on the training and validation splits and the test split read once. We denote the training, validation and test splits by $\mathcal{D}_{\text{tr}}$, $\mathcal{D}_{\text{val}}$ and $\mathcal{D}_{\text{te}}$, and introduce further notation in the following sections.

\subsection{Linear probing of a combination}
\label{sec:probing}
For a combination $S$, each member is normalised and the results are concatenated along the channel dimension,
\begin{equation}
  z_S(x) = \mathop{\Big\Vert}_{i\in S} n_i\!\big(F_i(x)\big) \in \mathbb{R}^{h\times w\times d_S},
  \label{eq:fused}
\end{equation}
where $\Vert$ denotes concatenation along channels, $z_S(x)$ is the fused feature map of $S$, $d_S=\sum_{i\in S}d_i$ is its number of channels, and $n_i$ normalises member $i$, either with a per-channel z-score using statistics of $\mathcal{D}_{\mathrm{tr}}$ or with a BatchNorm learned together with the head. For dense tasks, the linear head maps every token to the $C$ outputs of the task, with $C=1$ for regression, and upsamples bilinearly $\mathrm{Up}$ to the label resolution; for classification, it first averages the tokens $\mathrm{GAP}$:
\begin{equation}
\hat y=\mathrm{Up}\big(W z_S(x)+b\big)
\label{eq:probe}
\end{equation}

\begin{equation}
\hat y=W\,\mathrm{GAP}\big(z_S(x)\big)+b,   
\end{equation}
with $W\in\mathbb{R}^{C\times d_S}$ shared across tokens. Only $W$, $b$ and, when used, the BatchNorm parameters are trained on $\mathcal{D}_{\text{tr}}$, with cross-entropy for segmentation and classification and a masked per-chip RMSE for regression; we write $\mathrm{Val}(S)$ for the validation score of the resulting probe, oriented so that higher is better. A single member is the case $k=1$, and the best member on validation,
\begin{equation}
i^\star=\arg\max_i\ \mathrm{Val}(\{i\}),
\label{eq:reference}
\end{equation}
gives the reference that every combination should match or exceed.

\subsection{Selection families}
\label{sec:families}
A \emph{selection rule} maps the pool and the splits $\mathcal{D}_{\text{tr}}$, $\mathcal{D}_{\text{val}}$ to a combination $S$. We group rules into four families according to what decides the members of $S$ and their number $k$ (\cref{tab:families}).

\begin{table*}[t]
\centering
\small
\begin{tabular}{@{}p{0.2\linewidth}p{0.23\linewidth}p{0.5\linewidth}@{}}
\toprule
Family & What decides $S$ and $k$ & Methods \\
\midrule
Naive fusion & Fixed recipe & Models concat., best-layer concat., all-layers concat., low-rank fusion, gated sum, cross-attention \\
Criterion-based & A predefined rule & LogME, top-$k$ by learned gates ($k{=}7$, effective rank), random subsets \\
Similarity-based & Similarity between members & CKA medoids \\
Task-driven & The downstream task & Top-$k$ by probe, greedy forward, group lasso, top-$k$ router, k chosen on val \\
\bottomrule
\end{tabular}
\caption{\textbf{Selection families.} Families differ in what decides the members of a combination $S$ and their number $k$.}
\label{tab:families}
\end{table*}

\textbf{Naive fusion.}
In naive fusion, the recipe is fixed by design, with no search over combinations or their size. \emph{Models concatenation} takes the last layer of each model, and \emph{best-layer concatenation} takes, for each task, the layer of each model that scores best alone on the validation split $\mathcal{D}_{\mathrm{val}}$, each normalised with a z-score or a BatchNorm. \emph{All-layers concatenation} takes every member of the pool, normalised with a BatchNorm and projected to 128 channels before the head. Three learned operators also fuse members: \emph{low-rank fusion} projects each member to $r{=}32$ channels before concatenation and the \emph{gated sum} projects each member to 128 channels and adds them with input-dependent weights, both on the best layer of each model, while \emph{cross-attention} lets one learned query per grid cell attend over all members. Under a linear head, any linear per-member weighting is a special case of concatenation.

\textbf{Criterion-based selection.}
In criterion-based selection, a predefined rule, rather than the task, sets the members or their number. \emph{LogME}~\cite{you2021logme} ranks members by the evidence of a Bayesian linear model fitted to the training labels, which estimates how well a linear probe would do without training one, and keeps the $k$ best-ranked, with $k$ chosen on validation. \emph{Top-$k$} router with fixed $k$, with the gates of \cref{sec:instances}, keeps a fixed $k{=}7$, or sets $k$ from the effective rank of the selected members' training features, at its maximum or at its knee. Families differ by who chooses members and k, not by architecture. \emph{Random subsets} draw $k$ members at random and serve as a control.

\textbf{Similarity-based selection.}
In similarity-based selection, members are chosen by how similar their representations are. \emph{CKA medoids} compute linear CKA~\cite{kornblith2019similarity} between all members on the training split, $A_{ij}=\mathrm{CKA}(F_i,F_j)$, cluster them spectrally, and keep the medoid of each cluster $c$,
\begin{equation}
m_c=\arg\max_{i\in c}\ \textstyle\sum_{j\in c} A_{ij}.
\label{eq:medoid}
\end{equation}
The number of clusters is set by the silhouette score on $1-A$, or chosen on validation.

\textbf{Task-driven selection.}
In task-driven selection, the downstream task decides both: members are ranked by how much they help the task, and $k$ is chosen on validation. \emph{Top-$k$ by probe} keeps the members whose single-member probes score best on validation. \emph{Greedy forward selection}~\cite{caruana2004ensemble} adds, one at a time, the member that most improves the validation score of the fused probe. \emph{Group lasso}~\cite{yuan2006model} fits a probe on all members with a penalty on per-member blocks and keeps the members with the largest blocks. The \emph{top-$k$ router} learns a gate per member and keeps the $k$ members with the largest gates. MoEarths builds on this family (\cref{sec:moearths}), and \cref{sec:instances} details its four instances.

\subsection{MoEarths}
\label{sec:moearths}
MoEarths combines the pool of \cref{sec:formulation}, the linear probe of \cref{sec:probing}, and a task-driven selection rule. For every size $k$, a task-driven rule proposes a combination $S_k$ of $k$ members, chosen by how much they help the task. The size is chosen on validation,
\begin{equation}
k^\star=\arg\max_{k}\ \mathrm{Val}(S_k),
\label{eq:kstar}
\end{equation}
where $k\in\{1,\dots,25\}$, every $S_k$ is probed with the full protocol, and $k^\star$ is read from these runs. For top-$k$ by probe, greedy forward selection and group lasso, every $S_k$ comes from one ranking of the members, and each is probed with the full protocol. The router has no single ranking, because its gates are trained for a given $k$, so each $k$ needs its own training run. To keep the sweep affordable, the hyperparameters (learning rate and batch size) are searched once at $k{=}7$ and reused for every $k$ when choosing $k^\star$; we then repeat the search at $k^\star$ and report that retrained router. Both the members and $k$ thus come from the task, which distinguishes MoEarths from criterion- and similarity-based rules. Adding a GFM, or further layers of one, only adds members to $\mathcal{P}$, and nothing else in the pipeline changes. The four instances in \cref{sec:instances} differ only in how they propose $S_k$, and \cref{fig:overview} summarizes the pipeline.

\subsection{Task-driven instances}
\label{sec:instances}
The four instances share the pool, the probe, and the choice of $k$ (\cref{eq:kstar}); they differ only in how they propose $S_k$. Top-$k$ by probe, greedy forward selection, and group lasso probe z-scored members, while the router normalizes each member with a BatchNorm (\cref{eq:router}).

\textbf{Top-$k$ by probe.}
Each member is probed on its own, and $S_k$ holds the $k$ members with the highest $\mathrm{Val}(\{i\})$ (\cref{eq:reference}).

\textbf{Greedy forward selection.}
Starting from $S_0=\emptyset$, each step adds the member that most improves the validation score of the fused probe~\cite{caruana2004ensemble},
\begin{equation}
S_k=S_{k-1}\cup\Big\{\arg\max_{j\notin S_{k-1}}\ \mathrm{Val}\big(S_{k-1}\cup\{j\}\big)\Big\}.
\label{eq:greedy}
\end{equation}
To keep the search affordable, this ordering is built up to $k{=}24$ with the hyperparameters of the best single member and one seed; every resulting $S_k$ is then probed with the full protocol.

\textbf{Group lasso.}
A probe on all z-scored members is fitted on $\mathcal{D}_{\text{tr}}$ with a group penalty on the block $W_i$ of the head weights that reads member $i$~\cite{yuan2006model},
\begin{equation}
\min_{W,b}\ \mathcal{L}(W,b)+\lambda\textstyle\sum_{i=1}^{N}\sqrt{d_i}\,\lVert W_i\rVert_2 ,
\label{eq:glasso}
\end{equation}
where $\mathcal{L}$ is the task loss. The penalty serves only to rank members: for each $k$, we take the largest $\lambda$ on a grid that keeps at least $k$ blocks non-zero, and $S_k$ holds the $k$ members with the largest $\lVert W_i\rVert_2/\sqrt{d_i}$. Each $S_k$ is then probed without the penalty.

\textbf{Top-$k$ router.}
The router normalizes every member with a BatchNorm, scales it by a learnable gate $w_i$ (initialized to 1), and projects the concatenation to 128 channels with a linear map $P$,
\begin{equation}
z(x)=P\big[\,w_1\,\mathrm{BN}(F_1(x))\ \Vert\ \cdots\ \Vert\ w_N\,\mathrm{BN}(F_N(x))\,\big].
\label{eq:router}
\end{equation}
The router remains a linear probe. It is trained with
\begin{equation}
\mathcal{L}=\mathcal{L}_{\text{task}}+\lambda(e)\textstyle\sum_{i\notin \mathrm{Top}\text{-}k(|w|)} |w_i|,
\label{eq:routerpen}
\end{equation}
an $\ell_1$ penalty on the gates outside the current top-$k$ only, so $k$ is set directly, and the kept members are not shrunk. The weight $\lambda(e)$ is zero for 5 epochs and then grows quadratically to 2. At every evaluation, only the $k$ members with the largest $|w_i|$ are kept, which defines $S_k$, and the checkpoint is the best on validation among epochs where the other gates hold under 5\% of the gate mass (details and ablations in Supp.~\ref{sec:top-k}). Fixing $k{=}7$, or setting it by the effective rank, gives the criterion-based variants.

\section{Experiments}
\label{sec:experiments}

\subsection{Experimental setup}
\label{sec:setup}

\begin{table}[h!]
\centering
\footnotesize
\setlength{\tabcolsep}{3pt}
\resizebox{\columnwidth}{!}{%
\begin{tabular}{@{}lllcl@{}}
\toprule
Dataset & Task (classes) & Sensor & $T$ & Metric \\
\midrule
Kuro Siwo~\cite{kurosiwo} & Flood seg.\ (4) & Sentinel-1 & 3 & mIoU$\uparrow$ \\
BioMassters~\cite{biomassters} & Biomass regr. & Sentinel-2 & $\le$5 & RMSE$\downarrow$ \\
ForestNet~\cite{forestnet} & Driver class.\ (12) & Landsat-8 & 1 & Acc.$\uparrow$ \\
DynamicEarthNet~\cite{dynamicearthnet} & Land cover seg.\ (7) & PlanetScope & 6 & mIoU$\uparrow$ \\
PASTIS~\cite{pastis} & Crop seg.\ (20) & Sentinel-2 & 5 & mIoU$\uparrow$ \\
\bottomrule
\end{tabular}%
}
\caption{\textbf{Downstream tasks.} $T$: time steps fed to the models. Kuro Siwo and PASTIS each have one ignored class. Splits are in the supplementary material.}
\label{tab:datasets}
\end{table}

\textbf{Datasets and evaluation.}
We use five GEO-Bench-2 tasks~\cite{simumba2026geobench} with their official splits (\cref{tab:datasets}): flood segmentation on Kuro Siwo~\cite{kurosiwo}, biomass regression on BioMassters~\cite{biomassters}, deforestation-driver classification on ForestNet~\cite{forestnet}, land-cover segmentation on DynamicEarthNet~\cite{dynamicearthnet}, and crop segmentation on PASTIS~\cite{pastis}. We report mIoU over the classes present for segmentation, excluding ignored classes, accuracy for ForestNet, and RMSE for BioMassters, pooled over all valid pixels of the split and expressed in the original units. Input sensors, time steps and splits are listed in \cref{tab:datasets}, and dataset-specific preprocessing is in the supplementary material.

\textbf{Models.}
We combine \tessera~\cite{feng2026tesseratemporalembeddingssurface} (v2, 4 layers, 640 channels), \copfm~\cite{wang2025unifiedcopernicusfoundationmodel} (ViT-B/16, 12 layers, 768 channels) and \dino~\cite{simeoni2025dinov3} (ViT-L/16, every third of its 24 layers and the last, 1024 channels), which gives $N{=}25$ members. Each model receives the GEO-Bench-2-normalised input, and its features are extracted once and brought to the patch grid of the dataset. For time series, \tessera pools the acquisitions with its own attention, while \copfm and \dino embed each acquisition separately and average the features. Further details, including how each model handles sensors it was not trained on, are in the supplementary material.

\textbf{Protocol.}
Every probe is trained with AdamW (weight decay 0.01) for up to 50 epochs, with learning rate (log-uniform in $[10^{-6},10^{-2}]$) and batch size ($\{8,16,32\}$) chosen by 16 trials on validation following Optuna~\cite{akiba2019optuna}. The selected configuration is retrained with seeds 0, 1 and 2, and we report the test mean $\pm$ standard deviation over seeds. Early stopping (patience 10) and every other choice, including the combination and its size $k$, use the validation metric, never the loss, and the test split is read once, at the best validation checkpoint. The top-$k$ router is the exception: it trains for all 50 epochs and keeps the checkpoint described in \cref{sec:instances}. For BioMassters, probes are trained with a masked per-chip RMSE but evaluated with the pooled RMSE above.

\textbf{Compared methods.}
We compare against the reference, the best single member on validation (\cref{eq:reference}), and against each model alone, using its last layer, its best layer, or all of its layers. All families of \cref{sec:families} are run on the same pool, with the same probe and protocol.

\subsection{Results}
\label{sec:results}

\begin{table*}[h]
\centering
\caption{\textbf{Main results.} Test mean $\pm$ standard deviation over three seeds; small numbers: change from the best single layer (reference), in green when beyond seed noise, red when below it beyond noise, grey otherwise. Shaded box: the six baselines of the right block, which counts the tasks, out of five, where each method is at or above that baseline. BL-concat.: best-layer concatenation. Bold: best; underlined: second best per task.}
%\caption{\textbf{Main results.} Test mean $\pm$ standard deviation over three seeds. Small numbers: change from the best single layer (reference). Right block: number of tasks, out of five, where the method is at or above each baseline. Counts compare test means at the reported precision (one decimal; two for BioMassters). Bold: best; underlined: second best per task.}
\label{tab:main}
\resizebox{\textwidth}{!}{%
\providecommand{\mtGain}[1]{{\scriptsize\textcolor{green!50!black}{#1}}}%
\providecommand{\mtLoss}[1]{{\scriptsize\textcolor{red!70!black}{#1}}}%
\providecommand{\mtNoise}[1]{{\scriptsize\textcolor{gray}{#1}}}%
\providecommand{\mtCntGain}[1]{\textcolor{green!50!black}{#1}}%
\providecommand{\mtCntLoss}[1]{\textcolor{red!70!black}{#1}}%
\providecommand{\mtRefRow}{\rowcolor{gray!12}}%
\definecolor{mtblue}{RGB}{42,120,214}\definecolor{mtred}{RGB}{214,69,65}%
\definecolor{moe}{RGB}{98,80,214}%
\providecommand{\mtMoeRow}{\rowcolor{moe!7}}%
\setlength{\aboverulesep}{0pt}\setlength{\belowrulesep}{0pt}\renewcommand{\arraystretch}{1.18}%

\begin{tabular}{lccccc|*{6}{c}}
\toprule
 & Kuro Siwo & BioMassters & ForestNet & DynamicEarthNet & PASTIS & \multicolumn{6}{c}{At or above (tasks of 5)} \\
\cmidrule(l){7-12}
Method & mIoU $\uparrow$ & RMSE $\downarrow$ & Acc.\ $\uparrow$ & mIoU $\uparrow$ & mIoU $\uparrow$ & Tessera & CopFM & DINOv3 & Ref. & Concat. & BL-concat. \\
\midrule
\mtRefRow\multicolumn{6}{l|}{\emph{Baselines (columns of the right block)}} & & & & & & \\
\mtRefRow \tessera, last layer {\scriptsize[Tessera]} & \ci{49.9}{0.8}\,\mtLoss{$-$2.0} & \ci{55.76}{0.05}\,\mtLoss{+0.07} & \ci{40.8}{0.8}\,\mtLoss{$-$18.0} & \ci{22.6}{2.4}\,\mtLoss{$-$8.4} & \ci{36.8}{0.5}\,\mtNoise{$-$0.2} & -- & \mtCntLoss{2/5} & \mtCntLoss{2/5} & \mtCntLoss{0/5} & \mtCntLoss{1/5} & \mtCntLoss{0/5} \\
\mtRefRow \copfm, last layer {\scriptsize[CopFM]} & \ci{55.3}{0.7}\,\mtGain{+3.4} & \ci{57.42}{0.02}\,\mtLoss{+1.73} & \ci{51.8}{1.1}\,\mtLoss{$-$7.0} & \ci{31.2}{1.8}\,\mtNoise{+0.2} & \ci{22.2}{0.4}\,\mtLoss{$-$14.8} & 3/5 & -- & \mtCntLoss{2/5} & \mtCntLoss{2/5} & \mtCntLoss{1/5} & \mtCntLoss{1/5} \\
\mtRefRow \dino, last layer {\scriptsize[DINOv3]} & \ci{51.9}{0.9}\,\mtNoise{0.0} & \ci{56.45}{0.02}\,\mtLoss{+0.76} & \ci{57.5}{1.8}\,\mtNoise{$-$1.3} & \ci{34.9}{1.2}\,\mtGain{+3.9} & \ci{15.2}{0.4}\,\mtLoss{$-$21.8} & 3/5 & 3/5 & -- & \mtCntLoss{2/5} & \mtCntLoss{2/5} & \mtCntLoss{1/5} \\
\mtRefRow Best layer across models (reference) {\scriptsize[Ref.]} & \ci{51.9}{0.9} & \ci{55.69}{0.01} & \ci{58.8}{0.8} & \ci{31.0}{1.1} & \ci{37.0}{0.6} & \mtCntGain{5/5} & 3/5 & 4/5 & -- & \mtCntLoss{2/5} & \mtCntLoss{1/5} \\
\mtRefRow Models concatenation, last layers {\scriptsize[Concat.]} & \ci{55.1}{3.9}\,\mtNoise{+3.2} & \ci{54.05}{0.06}\,\mtGain{$-$1.64} & \ci{56.1}{0.5}\,\mtLoss{$-$2.7} & \ci{33.8}{1.3}\,\mtGain{+2.8} & \ci{36.8}{0.9}\,\mtNoise{$-$0.2} & \mtCntGain{5/5} & 4/5 & 3/5 & 3/5 & -- & \mtCntLoss{1/5} \\
\mtRefRow Best-layer concatenation {\scriptsize[BL-concat.]} & \ci{53.9}{1.4}\,\mtGain{+2.0} & \ci{54.03}{0.10}\,\mtGain{$-$1.66} & \ci{57.8}{0.9}\,\mtNoise{$-$1.0} & \ci{34.8}{1.8}\,\mtGain{+3.8} & \ci{37.1}{0.1}\,\mtNoise{+0.1} & \mtCntGain{5/5} & 4/5 & 4/5 & 4/5 & 4/5 & -- \\
\midrule
\multicolumn{6}{l|}{\emph{Single model, best layer (chosen on validation)}} & & & & & & \\
\tessera, best layer & \ci{49.9}{0.8}\,\mtLoss{$-$2.0} & \ci{55.69}{0.01}\,\mtNoise{0.00} & \ci{42.7}{0.4}\,\mtLoss{$-$16.1} & \ci{25.0}{0.9}\,\mtLoss{$-$6.0} & \ci{37.0}{0.6}\,\mtNoise{0.0} & \mtCntGain{5/5} & \mtCntLoss{2/5} & \mtCntLoss{2/5} & \mtCntLoss{2/5} & \mtCntLoss{1/5} & \mtCntLoss{0/5} \\
\copfm, best layer & \ci{57.6}{0.6}\,\mtGain{+5.7} & \ci{56.85}{0.02}\,\mtLoss{+1.16} & \ci{52.2}{0.8}\,\mtLoss{$-$6.6} & \ci{26.1}{4.1}\,\mtLoss{$-$4.9} & \ci{22.8}{0.2}\,\mtLoss{$-$14.2} & 3/5 & 4/5 & \mtCntLoss{2/5} & \mtCntLoss{1/5} & \mtCntLoss{1/5} & \mtCntLoss{1/5} \\
\dino, best layer & \ci{51.9}{0.9}\,\mtNoise{0.0} & \ci{56.31}{0.04}\,\mtLoss{+0.62} & \ci{58.8}{0.8}\,\mtNoise{0.0} & \ci{31.0}{1.1}\,\mtNoise{0.0} & \ci{16.3}{0.3}\,\mtLoss{$-$20.7} & 3/5 & \mtCntLoss{2/5} & 4/5 & 3/5 & \mtCntLoss{1/5} & \mtCntLoss{1/5} \\
\midrule
\multicolumn{6}{l|}{\emph{Concatenation with BatchNorm}} & & & & & & \\
Models concatenation + BatchNorm & \ci{58.8}{1.1}\,\mtGain{+6.9} & \ci{54.08}{0.02}\,\mtGain{$-$1.61} & \ci{57.5}{0.1}\,\mtLoss{$-$1.3} & \ci{37.0}{1.5}\,\mtGain{+6.0} & \ci{37.2}{0.2}\,\mtNoise{+0.2} & \mtCntGain{5/5} & \mtCntGain{5/5} & \mtCntGain{5/5} & 4/5 & 4/5 & 3/5 \\
Best-layer concatenation + BatchNorm & \ci{57.4}{1.7}\,\mtGain{+5.5} & \ci{54.00}{0.03}\,\mtGain{$-$1.69} & \ci{58.9}{1.3}\,\mtNoise{+0.1} & \ci{32.1}{2.1}\,\mtNoise{+1.1} & \ci{37.2}{0.2}\,\mtNoise{+0.3} & \mtCntGain{5/5} & \mtCntGain{5/5} & 4/5 & \mtCntGain{5/5} & 4/5 & 4/5 \\
\midrule
\multicolumn{6}{l|}{\emph{All-layers concatenation}} & & & & & & \\
\tessera, all layers & \ci{45.7}{4.2}\,\mtLoss{$-$6.2} & \ci{55.46}{0.09}\,\mtGain{$-$0.23} & \ci{41.7}{1.1}\,\mtLoss{$-$17.2} & \ci{23.7}{1.2}\,\mtLoss{$-$7.3} & \ci{37.8}{0.1}\,\mtGain{+0.8} & 4/5 & \mtCntLoss{2/5} & \mtCntLoss{2/5} & \mtCntLoss{2/5} & \mtCntLoss{1/5} & \mtCntLoss{1/5} \\
\copfm, all layers & \ci{57.8}{0.5}\,\mtGain{+5.9} & \ci{55.92}{0.12}\,\mtLoss{+0.24} & \ci{51.4}{0.6}\,\mtLoss{$-$7.4} & \ci{25.4}{3.4}\,\mtLoss{$-$5.5} & \ci{23.5}{0.1}\,\mtLoss{$-$13.5} & 3/5 & 3/5 & 3/5 & \mtCntLoss{1/5} & \mtCntLoss{1/5} & \mtCntLoss{1/5} \\
\dino, all layers & \ci{54.1}{1.0}\,\mtGain{+2.2} & \ci{55.22}{0.08}\,\mtGain{$-$0.47} & \underline{\ci{59.7}{0.7}}\,\mtNoise{+0.8} & \ci{34.5}{6.6}\,\mtNoise{+3.6} & \ci{17.0}{0.3}\,\mtLoss{$-$20.0} & 4/5 & 3/5 & 4/5 & 4/5 & \mtCntLoss{2/5} & \mtCntLoss{2/5} \\
All 25 layers, BatchNorm + projection to 128 & \textbf{\ci{60.2}{0.5}}\,\mtGain{+8.3} & \ci{53.34}{0.01}\,\mtGain{$-$2.35} & \ci{59.2}{0.3}\,\mtNoise{+0.4} & \ci{34.2}{3.2}\,\mtNoise{+3.2} & \ci{36.7}{0.1}\,\mtNoise{$-$0.3} & 4/5 & \mtCntGain{5/5} & 4/5 & 4/5 & 4/5 & 3/5 \\
\midrule
\multicolumn{6}{l|}{\emph{Naive fusion}} & & & & & & \\
Low-rank fusion ($r{=}32$) & \ci{58.3}{3.1}\,\mtGain{+6.4} & \ci{53.87}{0.08}\,\mtGain{$-$1.82} & \ci{58.5}{0.4}\,\mtNoise{$-$0.3} & \ci{35.7}{1.3}\,\mtGain{+4.7} & \ci{36.4}{0.3}\,\mtNoise{$-$0.6} & 4/5 & \mtCntGain{5/5} & \mtCntGain{5/5} & 3/5 & 4/5 & 4/5 \\
Gated sum & \ci{56.6}{3.2}\,\mtGain{+4.7} & \underline{\ci{52.76}{0.03}}\,\mtGain{$-$2.93} & \ci{59.3}{1.2}\,\mtNoise{+0.5} & \ci{36.2}{0.8}\,\mtGain{+5.2} & \ci{36.2}{1.2}\,\mtNoise{$-$0.8} & 4/5 & \mtCntGain{5/5} & \mtCntGain{5/5} & 4/5 & 4/5 & 4/5 \\
Cross-attention (all 25 layers) & \ci{58.4}{0.7}\,\mtGain{+6.5} & \textbf{\ci{52.01}{0.05}}\,\mtGain{$-$3.68} & \ci{58.5}{0.9}\,\mtNoise{$-$0.3} & \ci{36.5}{0.5}\,\mtGain{+5.5} & \ci{36.4}{0.8}\,\mtNoise{$-$0.6} & 4/5 & \mtCntGain{5/5} & \mtCntGain{5/5} & 3/5 & 4/5 & 4/5 \\
\midrule
\multicolumn{6}{l|}{\emph{Criterion-based selection}} & & & & & & \\
Top-$k$ router, $k{=}7$ & \ci{58.1}{1.2}\,\mtGain{+6.2} & \ci{53.73}{0.03}\,\mtGain{$-$1.96} & \ci{53.9}{2.3}\,\mtLoss{$-$4.9} & \ci{33.3}{1.3}\,\mtGain{+2.3} & \ci{36.8}{0.4}\,\mtNoise{$-$0.2} & \mtCntGain{5/5} & \mtCntGain{5/5} & 3/5 & 3/5 & 3/5 & \mtCntLoss{2/5} \\
Top-$k$ router, $k$ by effective rank (max.) & \ci{57.7}{1.0}\,\mtGain{+5.8} & \ci{53.34}{0.01}\,\mtGain{$-$2.35} & \ci{54.9}{1.1}\,\mtLoss{$-$3.9} & \ci{37.9}{1.6}\,\mtGain{+6.9} & \ci{37.2}{0.2}\,\mtNoise{+0.2} & \mtCntGain{5/5} & \mtCntGain{5/5} & 4/5 & 4/5 & 4/5 & 4/5 \\
Top-$k$ router, $k$ by effective rank (knee) & \ci{57.4}{0.5}\,\mtGain{+5.5} & \ci{53.73}{0.03}\,\mtGain{$-$1.96} & \ci{54.5}{1.8}\,\mtLoss{$-$4.3} & \textbf{\ci{39.3}{3.1}}\,\mtGain{+8.3} & \ci{37.0}{0.2}\,\mtNoise{0.0} & \mtCntGain{5/5} & \mtCntGain{5/5} & 4/5 & 4/5 & 4/5 & 3/5 \\
LogME & \ci{43.1}{5.3}\,\mtLoss{$-$8.8} & \ci{53.73}{0.00}\,\mtGain{$-$1.96} & \ci{59.1}{0.6}\,\mtNoise{+0.3} & \ci{36.9}{1.5}\,\mtGain{+5.9} & \ci{38.1}{0.3}\,\mtGain{+1.1} & 4/5 & 4/5 & 4/5 & 4/5 & 4/5 & 4/5 \\
Random subset & \ci{54.2}{3.2}\,\mtNoise{+2.3} & \ci{53.93}{0.24}\,\mtGain{$-$1.76} & \ci{59.0}{0.3}\,\mtNoise{+0.2} & \ci{33.7}{3.9}\,\mtNoise{+2.7} & \ci{36.5}{0.8}\,\mtNoise{$-$0.5} & 4/5 & 4/5 & 4/5 & 4/5 & \mtCntLoss{2/5} & 3/5 \\
\midrule
\multicolumn{6}{l|}{\emph{Similarity-based selection}} & & & & & & \\
CKA medoids, $k^\star$ by silhouette & \ci{38.2}{11.6}\,\mtLoss{$-$13.7} & \ci{54.05}{0.08}\,\mtGain{$-$1.64} & \ci{57.2}{0.3}\,\mtLoss{$-$1.6} & \underline{\ci{38.7}{0.6}}\,\mtGain{+7.7} & \ci{36.0}{0.5}\,\mtLoss{$-$1.0} & 3/5 & 4/5 & 3/5 & \mtCntLoss{2/5} & 3/5 & \mtCntLoss{1/5} \\
CKA medoids, $k$ on validation & \ci{54.9}{0.6}\,\mtGain{+3.0} & \ci{53.86}{0.07}\,\mtGain{$-$1.83} & \ci{59.0}{0.2}\,\mtNoise{+0.2} & \ci{34.2}{2.3}\,\mtGain{+3.2} & \ci{36.6}{0.6}\,\mtNoise{$-$0.4} & 4/5 & 4/5 & 4/5 & 4/5 & 3/5 & 3/5 \\
\midrule
\mtMoeRow\multicolumn{6}{l|}{\emph{Task-driven selection (MoEarths)}} & & & & & & \\
\mtMoeRow Greedy forward & \ci{55.4}{0.2}\,\mtGain{+3.5} & \ci{53.85}{0.07}\,\mtGain{$-$1.84} & \textbf{\ci{60.5}{0.6}}\,\mtGain{+1.7} & \ci{33.4}{4.2}\,\mtNoise{+2.4} & \underline{\ci{38.3}{0.2}}\,\mtGain{+1.3} & \mtCntGain{5/5} & \mtCntGain{5/5} & 4/5 & \mtCntGain{5/5} & 4/5 & 4/5 \\
\mtMoeRow Group lasso & \ci{57.9}{0.4}\,\mtGain{+6.0} & \ci{53.67}{0.02}\,\mtGain{$-$2.02} & \ci{59.1}{0.6}\,\mtNoise{+0.3} & \ci{34.6}{0.8}\,\mtGain{+3.6} & \ci{38.1}{0.2}\,\mtGain{+1.1} & \mtCntGain{5/5} & \mtCntGain{5/5} & 4/5 & \mtCntGain{5/5} & \mtCntGain{5/5} & 4/5 \\
\mtMoeRow Top-$k$ by probe & \ci{57.4}{1.0}\,\mtGain{+5.5} & \ci{53.67}{0.01}\,\mtGain{$-$2.02} & \ci{58.8}{1.6}\,\mtNoise{0.0} & \ci{35.4}{3.0}\,\mtGain{+4.4} & \textbf{\ci{38.4}{0.3}}\,\mtGain{+1.4} & \mtCntGain{5/5} & \mtCntGain{5/5} & \mtCntGain{5/5} & \mtCntGain{5/5} & \mtCntGain{5/5} & \mtCntGain{5/5} \\
\mtMoeRow Top-$k$ router, $k$ on validation & \underline{\ci{59.5}{0.8}}\,\mtGain{+7.6} & \ci{53.34}{0.01}\,\mtGain{$-$2.35} & \ci{59.2}{0.3}\,\mtNoise{+0.4} & \ci{36.1}{1.2}\,\mtGain{+5.1} & \underline{\ci{38.3}{0.3}}\,\mtGain{+1.3} & \mtCntGain{5/5} & \mtCntGain{5/5} & \mtCntGain{5/5} & \mtCntGain{5/5} & \mtCntGain{5/5} & \mtCntGain{5/5} \\
\bottomrule
\end{tabular}
}
\end{table*}

\textbf{MoEarths reliably improves on every single model.}
Task-driven selection is the only family whose methods all match or exceed the best single layer on every task (\cref{tab:main}). Top-$k$ by probe and top-$k$ router go further: they are the only methods that match or exceed all six baselines on every task. Of the two, the top-$k$ router improves more on four of the five tasks, with an equal or lower standard deviation on every task, clearly so on Kuro Siwo and BioMassters; on ForestNet, DynamicEarthNet and PASTIS the two are within seed noise. The top-$k$ router improves on the reference by 7.6 mIoU on Kuro Siwo, 2.35 RMSE on BioMassters, 5.1 mIoU on DynamicEarthNet and 1.3 mIoU on PASTIS, and matches it on ForestNet within noise. With respect to the other families, only best-layer concatenation with BatchNorm also stays at or above the reference on every task, with smaller margins on all five, and the top-$k$ router exceeds it on every task. 

\begin{figure*}[h]
\centering
\includegraphics[width=\textwidth]{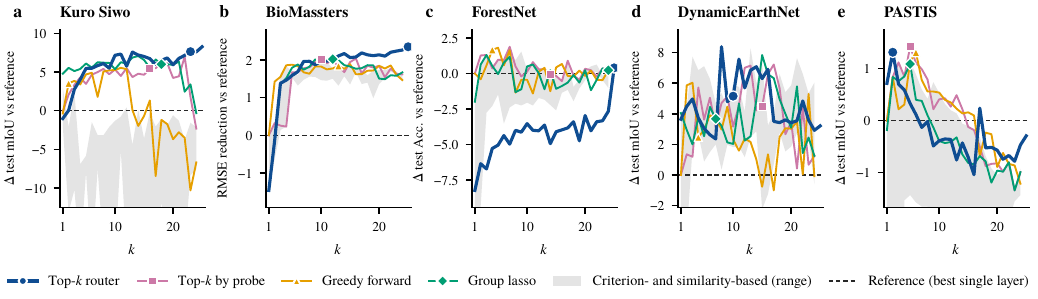}
\caption{\textbf{Change in test score relative to the reference as a function of the number of members $k$.} Lines: task-driven rules; markers: the $k$ chosen on validation. Grey band: range of the criterion- and similarity-based rules (LogME, random subsets, CKA medoids) at each $k$, clipped at the bottom on Kuro Siwo. Dashed line at zero: the reference (best single layer). The y-axis shows the difference to the reference in test mIoU (Kuro Siwo, DynamicEarthNet, PASTIS) or accuracy (ForestNet), and the reduction in RMSE for BioMassters, so higher is better in every panel. For the top-$k$ router, the curve uses the hyperparameters searched at $k{=}7$, except at the $k$ retrained with their own search, including the chosen $k$ and $k{=}25$; on ForestNet, the search at $k{=}25$ picks a much smaller learning rate, hence the final jump.}
%\caption{\textbf{Test score as a function of the number of members $k$.} Solid: task-driven rules; dashed: criterion- and similarity-based rules. Markers: the $k$ chosen on validation. Dotted: the reference. The BioMassters axis is flipped so that higher is better.}
\label{fig:k}
\end{figure*}

%\textbf{MoEarths adapts the number of members to each task.}
%The chosen $k$ ranges from 2 (greedy forward, Kuro Siwo) to 25 (top k router, ForestNet). For top-$k$ by probe, the score rises over the first members and falls as weaker ones are added: on PASTIS, test mIoU goes from 37.0 at $k{=}1$ to 38.4 at $k{=}5$ and back to 36.0 at $k{=}24$ (\cref{fig:k}). A $k$ fixed in advance cannot follow this: $k{=}7$ is above the reference on Kuro Siwo ($+6.2$) but below it on ForestNet ($-4.9$).

\textbf{MoEarths adapts the number of members to each task.}
The best number of members differs from task to task (\cref{fig:k}). On PASTIS, dominated by \tessera, the score of every rule falls as members are added beyond the first few: top-$k$ by probe goes from 38.4 mIoU at $k{=}5$ to 36.0 at $k{=}24$. On BioMassters, it rises and levels off, and the top-$k$ router keeps improving up to $k{=}25$. The $k$ chosen on validation lies close to the peak of each task-driven curve and ranges from 2 to 25 across rules and tasks. For top-$k$ by probe, the score rises over the first members and falls as weaker ones are added: on PASTIS, test mIoU goes from 37.0 at $k{=}1$ to 38.4 at $k{=}5$ and back to 36.0 at $k{=}24$ (\cref{fig:k}). A $k$ fixed in advance cannot follow this: $k{=}7$ is above the reference on Kuro Siwo ($+6.2$) but below it on ForestNet ($-4.9$).

\begin{figure*}[h]
\centering
\includegraphics[width=\textwidth]{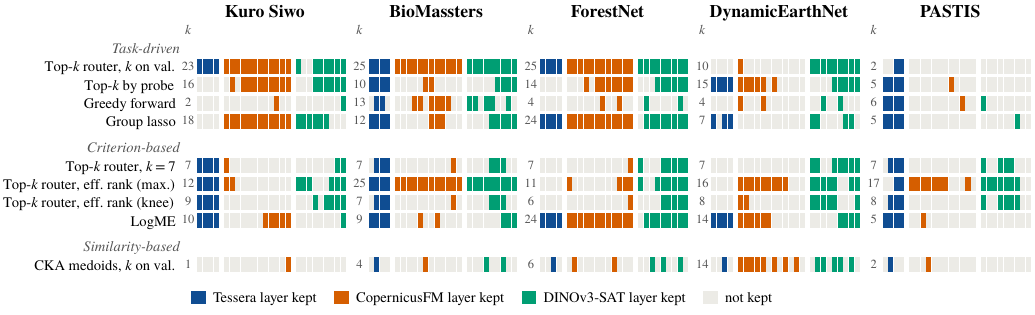}
%\caption{\textbf{Members kept at the chosen $k$.} One row per selection rule and task; coloured cells are kept members, and $k$ is given in brackets. Random subsets differ per seed and are omitted.}
\caption{\textbf{Which layers each rule keeps.} Each row is one selection rule, grouped by family; each cell is one of the 25 frozen layers (T: Tessera, C: CopernicusFM, D: DINOv3), coloured by model if the rule keeps it and grey otherwise. For each rule, $k$ is the number of layers it keeps (chosen on validation unless fixed). For top-$k$ router $k$ chosen on validation rows we show the $k$ layers kept by most seeds (ties broken by the best-validation seed).}
\label{fig:members}
\end{figure*}

\textbf{When one model suffices, MoEarths keeps only that model.}
A desirable property of a fusion is that, if one model alone suffices for a task, the fusion recovers it rather than diluting it with the others. On PASTIS, where \tessera leads the other models by 14 mIoU, the top-$k$ router keeps only two \tessera layers ($k{=}2$), and top-$k$ by probe, greedy forward, and group lasso keep their four layers and one other (\cref{fig:members}). All four improve on the reference by 1.1 to 1.4 mIoU, whereas every fusion that keeps the other models gains at most 0.3 mIoU, within seed noise. CKA medoids, which keep one member per group of similar layers, keep a single \tessera layer and only match the reference. On DynamicEarthNet, led slightly by \dino, the top-$k$ router keeps the \dino layers and one \copfm layer. ForestNet is the exception: \dino leads, and all its layers concatenated (59.7) are within noise of every task-driven method, yet these keep \copfm layers as well (greedy forward two of each, the top-$k$ router all 25). For ForestNet, keeping more members costs nothing, and MoEarths gets the top score with the Greedy Forward method. Moreover, which model dominates reflects both model quality and how well the input fits the model: TESSERA, for instance, receives Landsat-8 and PlanetScope bands mapped by nearest wavelength, an approximation it was not trained on (Supp.\ref{sec:supp_extraction}), and scores 40.8 on ForestNet against 57.5 for DINOv3. When no single model suffices, the task keeps many members: on Kuro Siwo, where \copfm leads, top-$k$ by probe, group lasso and the top-$k$ router keep 10 to 12 of its 12 layers and add layers of the other models, and the router exceeds all \copfm layers together (57.8) by 1.7 mIoU. Moreover, on BioMassters, where the best layers of the three models are close, the task-driven selections mix all three. This pattern comes from five tasks, so we read it as a hypothesis to be tested on a wider set.

\textbf{Letting the task decide avoids the failures of fixed rules.}
Each fixed, criterion- or similarity-based method improves on the reference on some tasks but falls behind on another. A fixed $k{=}7$ loses 4.9 points on ForestNet, LogME 8.8 mIoU on Kuro Siwo, and CKA medoids with $k^\star$ from the silhouette score 13.7 mIoU on Kuro Siwo. Representation similarity explains this failure. CKA groups the members largely by model, with the early \dino layers close to \copfm and the late ones apart (supplementary material). On Kuro Siwo, \tessera is nearly orthogonal to every other member while \copfm and \dino are almost redundant, so the silhouette score finds two clusters and CKA medoids keep T2 and C11, spending half of the combination on the weakest model ($-13.7$ mIoU). Similarity identifies distinct members, which, on the dominated tasks, it does not help. Conversely, task-driven rules do not avoid redundancy: the members they keep are often more similar to each other than random members, such as most \copfm layers on Kuro Siwo (mean CKA 0.84--0.91 against 0.64 for random subsets of the same size) or two \tessera layers with CKA 0.96 on PASTIS, and they still gain the most. CKA medoids keep the least redundant combinations, and gain the least. Random subsets with $k$ chosen on validation already improve on four tasks, so much of the gain comes from combining members at all; ranking them by the task removes the remaining failure. Adding all layers of one model is no substitute: all layers of \tessera fall below its last layer on Kuro Siwo (45.7 vs.\ 49.9 mIoU), so a wider head alone does not explain the gains. Finally, the best score on each task comes from a different method (\cref{tab:main}), so a method's peak says little; what task-driven selection offers is that it never falls behind the reference.

\textbf{Relation to findings on vision encoders.}
Studies of frozen vision encoders report that plain concatenation matches elaborate mixing~\cite{shi2024eagle} and that one encoder usually dominates~\cite{ding2026beyond,wang2026redundancy}, and work on sparse models reports that random routing matches learned routers~\cite{roller2021hash,zuo2022thor}. In EO, the first holds on three of five tasks: concatenation with BatchNorm is within noise of low-rank fusion, gated sum and cross-attention on Kuro Siwo, DynamicEarthNet and PASTIS, but cross-attention and gated sum are clearly better on BioMassters (52.01 and 52.76 vs.\ 54.08 RMSE). Dominance holds on PASTIS, where the router keeps two \tessera layers, but not where no model leads: on Kuro Siwo the router beats all \copfm layers together by 1.7 mIoU. Random subsets with $k$ chosen on validation recover part of the gain but fall behind task-driven selection on Kuro Siwo (54.2 vs.\ 59.5) and PASTIS (36.5 vs.\ 38.3), so the random-routing result does not carry over.

\textbf{Ablations.}
Four findings stand out (details in the supplementary material \cref{tab:main_ablation}). First, how $k$ is chosen matters. For the top-$k$ router, choosing $k$ on validation matches the test score of the best $k$ on four of five tasks and falls 1.8 mIoU short on DynamicEarthNet. Learning $k$ during training instead, with a sparsity penalty on the gates, loses up to 4.3 mIoU (PASTIS), and keeping all 25 members loses 1.6 mIoU on PASTIS, where the router keeps two \tessera layers. Compared with the same router keeping all 25 members, selection helps when one model dominates (PASTIS +1.6, DynamicEarthNet +1.9) and is neutral otherwise. For top-$k$ by probe, keeping 24 members instead of the chosen $k$ lowers the score on four of five tasks, by up to 7.8 mIoU on Kuro Siwo. 

Second, removing the projection to 128 channels of the top-k router has a task-dependent effect: removing it gains 2.0 mIoU on DynamicEarthNet, loses 1.5 points on ForestNet, and changes the other tasks by at most 0.3. Third, normalisation matters: per-member BatchNorm instead of a z-score improves the concatenation of last layers and of best layers on four of five tasks each, by up to 5.1 mIoU, and the concatenation of all 25 members on all five, by up to 17.7 mIoU. Finally, our conclusions concern linear probes: a two-layer MLP head raises single models by up to 10 mIoU on Kuro Siwo, which motivates testing task-driven selection with stronger heads (\cref{tab:abl_heads}).

%Two components matter most as we see in Tables \ref{tab:supplement}. First, the selection itself: For top-$k$ router, choosing k on validation matches the $k$ from the oracle on four of five tasks. Learning $k$ during training instead, with a sparsity penalty on the gates, loses 4.3 mIoU on PASTIS and 2.3 on Kuro Siwo, and keeping all 25 members loses 1.6 mIoU on PASTIS, where top-$k$ router chooses only a couple from Tessera. For top-$k$ by probe, keeping all but one member ($k{=}24$) instead of the chosen $k$ lowers the test score on four of five tasks, by up to 7.8 mIoU on Kuro Siwo (49.6 vs.\ 57.4). Second, the normalisation: per-member BatchNorm instead of a z-score improves the concatenation of last layers and of best layers on four of five tasks each, by up to 3.7 mIoU, and the concatenation of all 25 members on all five tasks, by 11.2 mIoU on Kuro Siwo. Per-task values are in the supplementary material.

\textbf{Limitations.}
Our study covers three GFMs, five tasks and linear probes, so whether the pattern holds for larger pools, other tasks and fine-tuned heads remains open. We study fusion at the representation level; output-level ensembles of per-model probes are not evaluated. Choices made on validation transfer well to test on BioMassters, ForestNet and PASTIS, and on Kuro Siwo test exceeds validation for most methods. On DynamicEarthNet, validation overestimates test, most for rules that make many choices on validation: the top-$k$ router (43.5 vs.\ 36.1 mIoU), group lasso (41.6 vs.\ 34.6) and greedy forward (40.2 vs.\ 33.4). The best single layer also drops, from 35.8 to 31.0, so every task-driven method still stays above it on test; the gap lowers the gains but does not reverse them. With three seeds, the ranking among the task-driven methods is only resolved where gaps exceed the seed noise; our conclusions rest on the comparison with the reference and with the other families.

\section{Conclusion}
\label{sec:conclusion}

%We introduced Mixture of Earths (MoEarths), a framework that fuses frozen GFMs by selecting members from a single pool of (model, layer) pairs. The downstream task decides which members to fuse and how many, with every choice made on validation and a linear probe reading the result, so that gains come from the combination rather than from the head. Across five GEO-Bench-2 tasks spanning segmentation, regression, and classification, task-driven selection is the only family whose methods all match or exceed the best single layer everywhere, and its strongest methods which are the top-k router and top-k probe, are the only ones that also match or exceed every concatenation baseline. Meanwhile, fixed, criterion- and similarity-based rules help on some tasks and hurt on others. The gain is largest when one model dominates a task, since selection recovers it rather than diluting it with weaker members, and there is still a small gain when the models are complementary. For the community, this means the model or fusion rule has to be adaptable and flexible for every task, letting the task guide the fusion. Our study is limited to three GFMs, five tasks, and linear probes; larger pools, fine-tuned heads, and further GFMs are the natural next step. 

We introduced MoEarths, a framework that fuses frozen GFMs by selecting members from a single pool of (model, layer) pairs: the downstream task decides which members to fuse and how many, with every choice made on validation and a linear probe reading the result. Across five GEO-Bench-2 tasks spanning segmentation, regression, and classification, task-driven selection is the only family whose methods all match or exceed the best single layer on every task, and two of its instances, the top-$k$ router and top-$k$ by probe, are the only methods that match or exceed every single-model and concatenation baseline, while fixed, criterion- and similarity-based rules help on some tasks and hurt on others. The top-$k$ router improves on the best single layer, but on tasks where the models are complementary this comes from fusing the members, since keeping all 25 members scores as well. Selection matters where one model dominates: it keeps that model instead of diluting it with the others. In practice, selecting over the layers of several GFMs gets more out of existing models without retraining them, since it only trains linear probes on cached features. Our study is limited to three GFMs, five tasks, and linear probes. Natural next steps are larger pools, to find which models combine well, stronger heads, and cheaper selection criteria, so that existing GFMs can be combined reliably for applications such as flood mapping or crop monitoring without training new models.

\section*{LLM Usage Statement}
We used Claude (Anthropic) as a writing and editing assistant: for proofreading and rephrasing sentences in the abstract, introduction, methods, results and conclusion, for suggesting LaTeX wording for some paragraphs, and for checking the text against the tables and the supplementary material for consistency. It was also used to help with figure layout and table formatting, and for editing and refining author-written code. It was NOT used for related work and citations, nor for data generation. All experiments, results, claims and final text were produced and verified by the authors, who take full responsibility for the content of this submission.

\section*{Acknoledments}
This work is a research outcome of the FDL Earth Systems Lab 2026 research sprint, a programme of ESA $\Phi$-lab delivered by Trillium Technologies. We thank the FDL organisers, mentors and reviewers for their guidance, and EuroSpace HPC for computing resources and support. C.O.H. acknowledges support from the European Union's Horizon Europe research and innovation programme under grant agreement No. 101214398 (ELLIOT). G.A. acknowledges support from the European Union's Horizon Europe research and innovation programme under grant agreement No 101296397 (PROTEUS).

{
    \small
    \bibliographystyle{ieeenat_fullname}
    \bibliography{main}
}

\clearpage
\setcounter{section}{0}
\renewcommand{\thesection}{\Alph{section}}
\renewcommand{\thesection}{\Alph{section}}
\setcounter{table}{0}
\renewcommand{\thetable}{S\arabic{table}}
\setcounter{figure}{0}
\renewcommand{\thefigure}{S\arabic{figure}}
\clearpage
\setcounter{page}{1}
\maketitlesupplementary

\section{Extended Related Work}\label{sec:extended_related_work}
\paragraph{Geospatial Foundation Models.}
GFMs are a current trend in EO~\citep{zhu2026foundations}. Early efforts such as Clay~\citep{clayWebsite}, SSL4EO-S12~\citep{wang2023ssl4eo}, and Scale-MAE~\citep{reed2023scale} established the feasibility of self-supervised pretraining on Earth Observation data. More recent architectures push toward richer multimodal and multitemporal representations and capturing broader spatial and spectral patterns across regions and timescales. This includes TerraMind~\citep{jakubik2025terramind}, SkySense~\citep{guo2024skysense}, Prithvi-EO-2.0~\citep{szwarcman2025prithvi}, and TESSERA~\citep{feng2026tesseratemporalembeddingssurface}. Their representations are commonly made available as precomputed embeddings or pre-trained weights, which can be applied to any downstream task off-the-shelf or with light fine-tuning.

\paragraph{Combining Models and their Parts.}
The idea of combining different models to improve performance is not novel. Ensembles commonly take averages or weighted averages of the predictions of multiple models that can even differ in kind~\citep{Samie_2026}. Model soups average or combine different models in the weight space instead, keeping inference time to a single pass but requiring all models to have the same architecture~\cite{wortsman2022modelsoupsaveragingweights}.
Foundation models that produce representations allow another approach: we combine the representations and, based on this, train a downstream model that uses them together. In a sense, the downstream head fuses these representations internally. A few works have explored this in the context of Earth Observation. \citet{vanderplas2026bettertogether} show that concatenating off-the-shelf EO embeddings can beat the best single model, though the benefit is task- and location-dependent and can also degrade performance. \citet{adorni2026eos} route the representations of a set of supervised specialist models into a generalist extractor, while, within a single model, \citet{lee2026beyond} recover complementary information by fusing intermediate and final layers. Each exploits a single axis of complementarity: \emph{across models} or \emph{across layers}.

\section{Dataset Specifics}

All datasets are taken from GEO-Bench-2 with its splits and per-band z-score normalisation. GEO-Bench-2 applies no cloud filtering, and neither do we. Acquisitions that are no-data or fall outside the target window are dropped, never zero-padded, so a sample may have fewer than $T$ steps. \cref{tab:datasets} summarises the inputs we use.

\textbf{Kuro Siwo} provides, per sample, three Sentinel-1 acquisitions (VV, VH): two before a flood and one after it, the latter possibly taken during the event, plus a DEM, which we do not use. GEO-Bench-2 stores only the flood date, shared by all three images; we recover the real acquisition dates of each event and area from the Kuro Siwo repository~\cite{NEURIPS2024_43612b06}. The class \emph{No Data} is ignored in training and evaluation.

\textbf{PASTIS} (PASTIS-R) provides 38--61 Sentinel-2 acquisitions (10 bands) per chip over France, plus ascending and descending Sentinel-1 series (VV, VH and their ratio). We use Sentinel-2; ascending VV, VH enter only the sensor ablation. We place five equally spaced targets between the first and last dates common to all chips (24 Sep 2018 to 12 Oct 2019, about 96 days apart) and, for each target, take the nearest unused acquisition within half the spacing. No step is missing in any chip, and the selected acquisitions deviate from their targets by 4.1 days on average (maximum 19). GEO-Bench-2 samples images evenly over the series but takes the dates of the last $T$ acquisitions, mispairing them whenever a chip has more than $T$ frames; we slice images and dates with the same indices.

\textbf{BioMassters} provides 12 monthly acquisitions of Sentinel-2 (10 bands) and Sentinel-1 (ascending and descending VV, VH), dated by month only, and no geolocation. We use Sentinel-2 and assign each month its 15th as day of year; ascending Sentinel-1 enters only the sensor ablation. GEO-Bench-2 zeroes valid acquisitions wherever another band is no-data, so we read both sensors from the raw rasters. Sentinel-2 coverage is uneven: December is present in only 15\% (train) to 19\% (test) of chips. We therefore select five evenly spaced months (Sep, Dec, Mar, May, Aug) with a tolerance of $\pm$1 month; missing months are dropped, leaving 69 / 71 / 87\% of train / validation / test chips with all five. The 8 chips with no valid Sentinel-2 month are excluded from training and evaluation.

\textbf{ForestNet} provides a single Landsat-8 image (6 bands: blue, green, red, NIR, SWIR1, SWIR2) per sample, with its date and location.

\textbf{DynamicEarthNet} provides daily PlanetScope imagery (about 3\,m; blue, green, red, NIR) over 75 areas of interest, January 2018 to December 2019, with one label per month, plus monthly Sentinel-2, which we do not use. We use GEO-Bench-2's weekly setting: the acquisitions on days 1, 5, 10, 15, 20 and 25 of each month. GEO-Bench-2 does not expose their dates; we read each one from the dataset's per-acquisition index.

\begin{table*}[t]
\centering
\caption{\textbf{Benchmarks.} Sensor: the input used in the main experiments. $T$: time steps fed to the models. Grid: token grid (input size in px). Splits follow GEO-Bench-2. All datasets except BioMassters provide the chip's location. $^{a}$Real acquisition dates; GEO-Bench-2 gives only the flood date (Feb 2015 -- Sep 2022). $^{b}$Months only, no year. $^{c}$Range of the acquisition dates over all chips.}
\label{tab:datasets}
\footnotesize
\setlength{\tabcolsep}{5pt}
\begin{tabular}{@{}lllcllcr@{}}
\toprule
Dataset & Task (classes) & Sensor & $T$ & Period & Grid (px) & Metric & Train / Val / Test \\
\midrule
Kuro Siwo~\cite{kurosiwo}              & Flood seg.\ (4, 1 ignored) & Sentinel-1  & 3      & Oct 2014 -- Sep 2022$^{a}$ & $14{\times}14$ (224) & mIoU $\uparrow$   & 4{,}000 / 1{,}000 / 2{,}000 \\
BioMassters~\cite{biomassters}         & Biomass regression         & Sentinel-2  & $\le$5 & Sep -- Aug$^{b}$           & $16{\times}16$ (256) & RMSE $\downarrow$ & 4{,}011 / 1{,}739 / 2{,}776 \\
ForestNet~\cite{forestnet}             & Driver class.\ (12)        & Landsat-8   & 1      & Jan 2013 -- Jun 2020       & $20{\times}20$ (332) & Acc.\ $\uparrow$  & 6{,}464 / 989 / 993 \\
DynamicEarthNet~\cite{dynamicearthnet} & Land-cover seg.\ (7)       & PlanetScope & 6      & Jan 2018 -- Dec 2019       & $32{\times}32$ (512) & mIoU $\uparrow$   & 700 / 100 / 200 \\
PASTIS~\cite{pastis}                   & Crop seg.\ (20, 1 ignored) & Sentinel-2  & 5      & Sep 2018 -- Oct 2019$^{c}$ & $8{\times}8$ (128)   & mIoU $\uparrow$   & 1{,}455 / 482 / 496 \\
\bottomrule
\end{tabular}

\end{table*}

\section{Models} 

We compare three GFMs that differ in architecture, pretraining data and how they handle sensors and time (\cref{tab:models}).

\textbf{\tessera}~\cite{feng2026tesseratemporalembeddingssurface} is a per-pixel model trained on annual Sentinel-1 and Sentinel-2 time series. It has one Transformer encoder per sensor, which attends over a pixel's acquisitions and pools them into a single representation, with no spatial context. We use v2, a 44M-parameter student distilled from a 2B-parameter teacher.

\textbf{\copfm}~\cite{wang2025unifiedcopernicusfoundationmodel} is a ViT-B/16 trained on single-date images from Sentinel-1 to Sentinel-5P and a DEM. A hypernetwork builds the patch embedding from each band's wavelength and bandwidth, so it accepts any set of bands, and acquisition time, location and area can be passed as metadata.

\textbf{\dino-SAT}~\cite{simeoni2025dinov3} is a ViT-L/16 distilled from the 7B-parameter DINOv3 trained on SAT-493M, 493 million 0.6\,m RGB crops of Maxar imagery. It takes RGB only and has no notion of sensor, time or location.

\begin{table*}[t]
\centering
\caption{\textbf{The three GFMs combined in \ours.}}
\label{tab:models}
\footnotesize
\setlength{\tabcolsep}{4pt}
\renewcommand{\arraystretch}{1.25}
% Body of the foundation-model table (tab:models); the float, caption and label are in sec/setup_v2.tex.
% v2 (2026-11-01): the "Members" row and TESSERA v2 / Copernicus-FM-Base facts come from the LUMI v2 caches
% (PLAN.md, HANDOFF_v2.md §4, co-authors' notes in sec/X_suppl.tex).
\begin{tabular}{@{}l p{0.25\textwidth} p{0.26\textwidth} p{0.26\textwidth}@{}}
\toprule
 & \textbf{\tessera}~\cite{feng2026tesseratemporalembeddingssurface} & \textbf{\copfm}~\cite{wang2025unifiedcopernicusfoundationmodel} & \textbf{\dino-SAT}~\cite{simeoni2025dinov3} \\
\midrule
Backbone & Per-pixel Transformer encoders for Sentinel-1 and Sentinel-2 with attention pooling over time; 4 blocks, 640-d & ViT-B/16 with dynamic hypernetwork patch and metadata embedding; 12 blocks, 768-d & ViT-L/16, 300M parameters (SAT-493M variant); 24 blocks, 1024-d \\
Objective & Contrastive (Barlow-Twins style), invariant to observation sparsity & Masked image modeling with continual distillation & Self-distillation (DINO + iBOT, teacher--student) \\
Sensors & Sentinel-1 (SAR) and Sentinel-2 (multispectral) & Spectral and non-spectral sources across Sentinel-1 to 5P and DEM & RGB only \\
Spatial resolution & 10\,m, pixel-wise, no spatial context & 10\,m (S1/S2) to 1\,km (S5P); multi-resolution across sensors & 0.6\,m GSD RGB tiles \\
Temporal design & Time series, pooled by the model & None: frames encoded independently & None: frames encoded independently \\
Pretraining data & ${\sim}$800M d-pixels, downsampled 400:1 from the global Sentinel-1/2 archive & Copernicus-Pretrain: 18.7M images across ${\sim}$310k grid cells & 493M single-date 0.6\,m RGB tiles (SAT-493M) \\
Members in the pool & 4 (all layers) & 12 (all layers) & 9 (every third layer and the last) \\
\bottomrule
\end{tabular}

\end{table*}

\section{Feature Extraction}
\label{sec:supp_extraction}

\cref{tab:models} summarises the three models. For every model we extract every layer listed there, feed GEO-Bench-2-normalised inputs rather than each model's pretraining statistics, and bring the output to the 16-px patch grid of \cref{tab:datasets}.

\textbf{\tessera} has one backbone per sensor and is the only model with a temporal mechanism: it takes the full sequence with each acquisition's day of year and, at every layer, collapses time with its attention pooling. It receives no year, so acquisitions from different years are not distinguished: on Kuro~Siwo, 2{,}173 of the 7{,}000 chips have pre- and post-event images in different years, \eg pre-event images from December 2019 and January 2020. Its Sentinel-2 backbone expects ten fixed bands; for Landsat-8 and PlanetScope, each slot receives the available band with the nearest centre wavelength (Landsat-8: B05, B06 $\leftarrow$ red; B07, B08, B8A $\leftarrow$ NIR; PlanetScope: B05 $\leftarrow$ red; B06--B12 $\leftarrow$ NIR), an approximation the model was not trained on. \tessera outputs one vector per pixel, which we average over $16{\times}16$ blocks; ForestNet's 332-px images are cropped to 320\,px for this.

\textbf{\copfm} has no temporal mechanism: for $T>1$ we embed each acquisition independently and average the dense features over the steps that were kept. Each acquisition's day of year and the chip's longitude and latitude are passed as metadata (no location for BioMassters). Its spectral hypernetwork accepts any band set, so it receives every available band with its true centre wavelength and bandwidth.

\textbf{\dino-SAT} takes RGB only and no metadata. Time is handled as for \copfm. Optical sensors provide their real red, green and blue bands; Sentinel-1 is fed as a pseudo-RGB image (VV, VH, VV).

\section{Protocol}
\label{sec:supp_protocol}

\textbf{Members and probe.} All methods use the cached features of the 25 members (\cref{sec:supp_extraction}) and keep the backbones frozen. By default, each member is z-scored per channel with statistics fitted once on all patch tokens of the training split and applied unchanged to validation and test; the BatchNorm variants instead learn one BatchNorm per member together with the head. The normalised members are concatenated along channels and read by a linear head: a $1{\times}1$ convolution followed by bilinear upsampling to the label resolution for the dense tasks (Kuro Siwo, BioMassters, DynamicEarthNet, PASTIS), and global average pooling followed by a linear layer for ForestNet.

\textbf{Training and search.} Every probe is trained with AdamW (weight decay 0.01) for up to 50 epochs, with early stopping after 10 epochs without improvement of the validation metric (never the loss), keeping the best validation epoch. The learning rate (log-uniform in $[10^{-6},10^{-2}]$) and the batch size ($\{8,16,32\}$) are chosen per configuration by 16 trials of TPE search on validation~\cite{akiba2019optuna}. The selected configuration is retrained with seeds 0, 1 and 2, which fix the head initialisation and the batch order, and we report the test mean $\pm$ SD over seeds. The test split is read once, at the best validation checkpoint, and never used for any choice. The top-$k$ router is the exception: it trains for all 50 epochs and keeps the checkpoint described in \cref{sec:supp_methods}.

\textbf{Metrics and losses.} Kuro Siwo, PASTIS and DynamicEarthNet use mIoU (\%) over the classes present, excluding the ignored class, with a cross-entropy loss that ignores the same class. BioMassters uses RMSE pooled over all valid pixels of the split, in the original units; probes are trained with a masked per-chip RMSE. ForestNet uses top-1 accuracy with a cross-entropy loss.

\textbf{Reference.} The best layer of each model is the one whose single-member probe scores best on validation; the reference is the best of these three layers, again on validation.

\section{Selection Methods}
\label{sec:supp_methods}

\paragraph{Naive fusion.}
Here the members are the same for every task. \emph{Models concatenation} uses the last layer of each model (T3, C11, D23; 2{,}432 channels), with z-score or with BatchNorm per member. \emph{Best-layer concatenation} uses the best layer of each model instead. Low-rank fusion and the gated sum also work on the best layers. \emph{Low-rank fusion} projects each member to $r{=}32$ channels and then concatenates them. The \emph{gated sum} projects each member to 128 channels and adds them with weights that depend on the input, computed per grid cell as a softmax over members. \emph{Cross-attention} uses all 25 members: each is projected to 128 channels, and at every grid cell one learned query attends over them with 4 heads. \emph{All 25 layers, BatchNorm + projection to 128} is the top-$k$ router (described below) with $k{=}25$, so nothing is selected. With a linear head, any linear weighting of the members is already a special case of concatenation.

\paragraph{Criterion-based selection.}
In this family, a predefined rule decides which members to keep, not the validation score of the fused probe. \emph{LogME}~\cite{you2021logme} ranks members by the evidence of a Bayesian linear model fitted on the training labels. It estimates how well a linear probe would perform without training. We keep the $k$ best-ranked members and choose $k$ between 1 and 24 on validation. \emph{Random subsets} are the control: they draw $k$ members at random (three draws, one per seed, each with its own search), and choose $k$ on validation using the mean over the draws. The \emph{top-$k$ router} with a fixed $k{=}7$, or with $k$ set by the effective rank, also belongs to this family. The effective rank of a set of members is $\exp(-\sum_i p_i\log p_i)$, where $p_i$ are the normalised singular values of their training features (6{,}000 training tokens, each member standardised with training statistics)~\cite{garrido2023rankme}; it uses no labels. For each $k$, it is computed on the members the router keeps at that $k$; \emph{max.} takes the $k$ with the largest effective rank, and \emph{knee} the Kneedle point of the curve over $k$~\cite{satopaa2011finding}.

\paragraph{Similarity-based selection.}
\emph{CKA medoids} compute linear CKA~\cite{kornblith2019similarity} between all members on 100{,}000 training tokens, $S_{ij}=\mathrm{CKA}(F_i,F_j)$. They cluster $S$ spectrally and keep the medoid of each cluster, $m_c=\argmax_{i\in c}\sum_{j\in c}S_{ij}$. This gives one representative per group of redundant members and uses no labels. The number of clusters comes from the silhouette score on $1-S$ ($k^\star$), or is chosen on validation between 1 and 24.

\paragraph{Task-driven selection (\ours).}
Here the validation score of the downstream task decides both which members to keep and how many. Every candidate subset is fully trained, and $k$ is chosen on validation. \emph{Top-$k$ by probe} keeps the $k$ members whose single-member probes score best on validation. \emph{Greedy forward selection}~\cite{caruana2004ensemble} starts from the best single member and keeps adding the member that most improves the validation score of the concatenation. During this search, each candidate is trained once, with the hyperparameters of the first member. We then train every prefix of the path with the standard protocol and keep the best one on validation. \emph{Group lasso} trains the linear head on all 25 members with the penalty $\lambda \sum_m \sqrt{d_m}\,\lVert W_m\rVert_2$, where $W_m$ is the weight block of member $m$ and $d_m$ is its number of channels, for a grid of $\lambda$ values. For each $k$, we take the largest $\lambda$ that still leaves at least $k$ members, keep the $k$ members with the largest normalised block norms, and retrain them without the penalty. For these three instances, $k$ goes from 1 to 24. The fourth instance, the top-$k$ router with $k$ chosen on validation, is described next.

\paragraph{Top-$k$ router.}
The router is a selection mechanism: given $k$, its learned gates choose the $k$ members. How $k$ is set decides the family: on validation, the router is the fourth task-driven instance of \ours; with a fixed $k{=}7$ or $k$ set by the effective rank, it is criterion-based. Inspired by Adorni~\etal~\cite{adorni2026eos}, each member goes through its own BatchNorm and is scaled by a learnable gate $w_i$, initialised at 1. The 25 members are concatenated, projected to 128 channels with a $1{\times}1$ convolution, and passed to the linear head. This method reads the raw features, so BatchNorm is its only normalisation. During training, every member is kept, and we add a penalty on the gate mass outside the current top-$k$,
\begin{equation}
  R(w)=\textstyle\sum_{i}|w_i| - \sum_{i\in\topk(|w|)}|w_i|,
  \label{eq:gate_supp}
\end{equation}
with a weight $\lambda(e)$ that is zero for the first 5 epochs and then grows quadratically, $\lambda(e)=2\big(\tfrac{e-5}{45}\big)^2$, reaching 2 at the last epoch. At every evaluation, on validation and on test, only the $k$ members with the largest $|w_i|$ are kept and the others are set to zero, which defines $S_k$. We train for 50 epochs without early stopping and keep the best validation epoch among those where the gates outside the top-$k$ hold less than 5\% of the gate mass (the last epoch if none does); in every run, the kept checkpoint has less than 2\% of the gate mass outside the top-$k$. For $k$ chosen on validation, we sweep $k$ from 1 to 25 using the hyperparameters found at $k{=}7$, pick $k$ on validation, and retrain that $k$ with its own search. With $k{=}25$, nothing is selected, and the router becomes a BatchNorm concatenation of all members with learned gates and a linear projection.

\section{Ablations}

\subsection{Selection and normalisation}
\label{sec:supp_abl_general}

\Cref{tab:main_ablation} gives the per-task values of the ablations summarised in the main text, and \cref{tab:supp_val} the validation scores of the top-$k$ router rows of the main table.

\begin{table*}[t]
\centering
\caption{\textbf{Ablations.} Test mean $\pm$ standard deviation over three seeds. \emph{How $k$ is chosen and trained}: the top-$k$ router with $k$ chosen on validation and retrained with its own search (the main-table row), or at the same $k$ with the hyperparameters of the $k{=}7$ search; fixed to all 25 members; set to the $k$ with the best test score (oracle, not a valid selection rule); or learned during training by keeping the gates that survive a sparsity penalty: L1 on max-normalised gates, L0 with hard-concrete gates, or softmax gates with an annealed temperature (no projection, penalty strength chosen on validation). \emph{Selection}: top-$k$ by probe at the chosen $k$ against $k{=}24$. \emph{Normalisation}: z-score against per-member BatchNorm for two concatenations, without projection.}
\label{tab:main_ablation}
\small
\begin{tabular}{@{}lccccc@{}}
\toprule
 & Kuro Siwo & BioMassters & ForestNet & DynamicEarthNet & PASTIS \\
 & mIoU$\uparrow$ & RMSE$\downarrow$ & Acc.$\uparrow$ & mIoU$\uparrow$ & mIoU$\uparrow$ \\
\midrule
\multicolumn{6}{@{}l}{\textit{How $k$ is chosen and trained (top-$k$ router)}} \\
$k$ on validation & 59.5$\pm$0.8 & 53.34$\pm$0.01 & 59.2$\pm$0.3 & 36.1$\pm$1.2 & 38.3$\pm$0.3 \\
$k$ on validation, hyperparameters of the $k{=}7$ search & 58.5$\pm$1.5 & 53.39$\pm$0.02 & 56.7$\pm$2.4 & 38.2$\pm$0.9 & 38.2$\pm$0.3 \\
$k{=}25$ (all members) & 60.2$\pm$0.5 & 53.34$\pm$0.01 & 59.2$\pm$0.3 & 34.2$\pm$3.2 & 36.7$\pm$0.1 \\
$k$ with the best test score (oracle) & 59.5$\pm$0.9 & 53.34$\pm$0.01 & 59.2$\pm$0.3 & 37.9$\pm$1.6 & 38.3$\pm$0.3 \\
$k$ learned during training (L1) & 57.2$\pm$1.8 & 53.37$\pm$0.04 & 59.2$\pm$0.7 & 36.6$\pm$2.8 & 34.0$\pm$0.8 \\
$k$ learned during training (L0) & 54.0$\pm$1.5 & 56.82$\pm$0.26 & 59.3$\pm$0.4 & 34.3$\pm$1.3 & 35.2$\pm$0.1 \\
$k$ learned during training (softmax) & 56.7$\pm$2.4 & 56.85$\pm$1.45 & 57.3$\pm$0.8 & 31.3$\pm$5.4 & 29.0$\pm$0.7 \\
\midrule
\multicolumn{6}{@{}l}{\textit{Selection}} \\
Top-$k$ by probe, chosen $k$ & 57.4$\pm$1.0 & 53.67$\pm$0.01 & 58.8$\pm$1.6 & 35.4$\pm$3.0 & 38.4$\pm$0.3 \\
Top-$k$ by probe, $k{=}24$ & 49.6$\pm$3.3 & 54.07$\pm$0.27 & 59.1$\pm$0.6 & 32.2$\pm$2.0 & 36.0$\pm$0.1 \\
\midrule
\multicolumn{6}{@{}l}{\textit{Normalisation}} \\
Last layers, z-score & 53.7$\pm$2.7 & 54.05$\pm$0.06 & 56.1$\pm$0.5 & 33.8$\pm$1.3 & 36.8$\pm$0.9 \\
Last layers, BatchNorm & 58.8$\pm$1.1 & 54.08$\pm$0.02 & 57.5$\pm$0.1 & 37.0$\pm$1.5 & 37.2$\pm$0.2 \\
All 25 members, z-score & 41.6$\pm$4.5 & 54.09$\pm$0.17 & 58.3$\pm$0.2 & 34.1$\pm$4.1 & 35.7$\pm$0.1 \\
All 25 members, BatchNorm & 59.4$\pm$0.9 & 53.74$\pm$0.22 & 60.1$\pm$0.7 & 34.4$\pm$4.0 & 36.8$\pm$0.4 \\
\bottomrule
\end{tabular}
\end{table*}

\begin{table*}[t]
\centering
\small
\caption{\textbf{Validation scores of the top-$k$ router rows of the main table.} Validation mean $\pm$ standard deviation over three seeds, from the same runs as the test scores. $k$: 7; effective rank (max.) 12/25/11/16/17 and (knee) 9/7/6/8/8; on validation 23/25/25/10/2 (Kuro Siwo/BioMassters/ForestNet/DynamicEarthNet/PASTIS); 25 for the last row, which is the router at $k{=}25$. $k$ on validation is chosen on the sweep with the hyperparameters of the $k{=}7$ search, before the retraining reported here, so its retrained validation score need not be the highest of the rows.}
\begin{tabular}{@{}lccccc@{}}
\toprule
 & Kuro Siwo & BioMassters & ForestNet & DynamicEarthNet & PASTIS \\
 & mIoU$\uparrow$ & RMSE$\downarrow$ & Acc.$\uparrow$ & mIoU$\uparrow$ & mIoU$\uparrow$ \\
\midrule
Top-$k$ router, $k{=}7$ & 54.0$\pm$0.8 & 53.14$\pm$0.04 & 57.0$\pm$0.2 & 43.2$\pm$1.4 & 37.3$\pm$0.2 \\
Top-$k$ router, $k$ by effective rank (max.) & 54.8$\pm$0.6 & 52.73$\pm$0.02 & 57.7$\pm$0.7 & 43.2$\pm$2.2 & 37.3$\pm$0.1 \\
Top-$k$ router, $k$ by effective rank (knee) & 53.9$\pm$1.0 & 53.14$\pm$0.04 & 58.2$\pm$0.6 & 43.8$\pm$1.3 & 37.5$\pm$0.1 \\
Top-$k$ router, $k$ on validation & 55.1$\pm$0.2 & 52.73$\pm$0.02 & 60.8$\pm$0.2 & 43.5$\pm$2.5 & 38.5$\pm$0.2 \\
All 25 layers, BatchNorm + projection to 128 & 55.4$\pm$0.2 & 52.73$\pm$0.02 & 60.8$\pm$0.2 & 42.4$\pm$1.6 & 36.9$\pm$0.1 \\
\bottomrule
\end{tabular}
\label{tab:supp_val}
\end{table*}

\subsection{Non-linear heads}

\begin{table*}[t]
\centering
\caption{\textbf{Linear probe vs non-linear heads.} Test score, mean $\pm$ SD over 3 seeds. Beside each non-linear score: its change from the linear probe on the same input, \gain{green} when better and \loss{red} when worse beyond seed noise, grey otherwise (BioMassters: RMSE, negative is better). MLP: two-layer per-pixel MLP to 128 channels, then the linear head. U-Net on the dense tasks, Efficient Probing (EP) head on ForestNet, trained for the router only. For the router, all heads read the same members, the $k$ chosen on validation for the linear router (23/25/25/10/2 for Kuro~Siwo/BioMassters/ForestNet/DynamicEarthNet/PASTIS). Each head has its own 16-trial learning-rate and batch-size search. On Kuro~Siwo, \tessera and \copfm receive each image's real acquisition date. Bold: best; underlined: second best per task.}
\label{tab:abl_heads}
\small
\setlength{\tabcolsep}{6pt}

\small
\setlength{\tabcolsep}{6pt}
\begin{tabular}{@{}lccccc@{}}
\toprule
Head and input & Kuro Siwo & BioMassters & ForestNet & DynamicEarthNet & PASTIS \\
       & mIoU $\uparrow$ & RMSE $\downarrow$ & Acc.\ $\uparrow$ & mIoU $\uparrow$ & mIoU $\uparrow$ \\
\midrule
\multicolumn{6}{@{}l}{\emph{Reference: best single layer, chosen on validation}} \\
Linear probe & \ci{51.9}{0.9} & \ci{55.69}{0.01} & \underline{\ci{58.8}{0.8}} & \ci{31.0}{1.1} & \ci{37.0}{0.6} \\
\midrule
\multicolumn{6}{@{}l}{\emph{\tessera, last layer}} \\
Linear probe & \ci{49.9}{0.8} & \ci{55.76}{0.05} & \ci{40.8}{0.8} & \ci{22.6}{2.4} & \ci{36.8}{0.5} \\
MLP & \ci{60.2}{0.5}\,\gain{+10.3} & \ci{53.53}{0.04}\,\gain{$-$2.23} & \ci{45.3}{0.8}\,\gain{+4.5} & \ci{20.7}{2.6}\,{\scriptsize\textcolor{gray}{$-$1.9}} & \underline{\ci{38.1}{0.3}}\,\gain{+1.3} \\
\midrule
\multicolumn{6}{@{}l}{\emph{\copfm, last layer}} \\
Linear probe & \ci{55.3}{0.7} & \ci{57.42}{0.02} & \ci{51.8}{1.1} & \ci{31.2}{1.8} & \ci{22.2}{0.4} \\
MLP & \textbf{\ci{65.4}{0.5}}\,\gain{+10.1} & \ci{53.72}{0.08}\,\gain{$-$3.70} & \ci{52.6}{0.7}\,{\scriptsize\textcolor{gray}{+0.8}} & \ci{27.2}{1.2}\,\loss{$-$4.0} & \ci{24.6}{0.4}\,\gain{+2.4} \\
\midrule
\multicolumn{6}{@{}l}{\emph{\dino, last layer}} \\
Linear probe & \ci{51.9}{0.9} & \ci{56.45}{0.02} & \ci{57.5}{1.8} & \ci{34.9}{1.2} & \ci{15.2}{0.4} \\
MLP & \ci{61.6}{0.4}\,\gain{+9.7} & \ci{53.65}{0.03}\,\gain{$-$2.80} & \ci{57.9}{1.6}\,{\scriptsize\textcolor{gray}{+0.4}} & \ci{36.7}{1.4}\,{\scriptsize\textcolor{gray}{+1.8}} & \ci{16.6}{0.5}\,\gain{+1.4} \\
\midrule
\multicolumn{6}{@{}l}{\emph{Last-layer concatenation, BatchNorm}} \\
Linear probe & \ci{58.8}{1.1} & \ci{54.08}{0.02} & \ci{57.5}{0.1} & \ci{37.0}{1.5} & \ci{37.2}{0.2} \\
MLP & \underline{\ci{61.9}{0.7}}\,\gain{+3.1} & \ci{52.21}{0.07}\,\gain{$-$1.87} & \ci{58.2}{0.2}\,\gain{+0.7} & \textbf{\ci{38.4}{1.1}}\,{\scriptsize\textcolor{gray}{+1.4}} & \underline{\ci{38.1}{0.1}}\,\gain{+0.9} \\
\midrule
\multicolumn{6}{@{}l}{\emph{Top-$k$ router, $k$ on validation}} \\
Linear probe & \ci{59.5}{0.8} & \ci{53.34}{0.01} & \textbf{\ci{59.2}{0.3}} & \ci{36.1}{1.2} & \textbf{\ci{38.3}{0.3}} \\
MLP & \ci{61.3}{0.5}\,\gain{+1.7} & \underline{\ci{51.90}{0.02}}\,\gain{$-$1.44} & \ci{58.1}{1.6}\,{\scriptsize\textcolor{gray}{$-$1.1}} & \underline{\ci{38.2}{1.0}}\,\gain{+2.1} & \ci{37.0}{1.1}\,\loss{$-$1.3} \\
U-Net (EP on ForestNet) & \ci{58.1}{2.0}\,{\scriptsize\textcolor{gray}{$-$1.4}} & \textbf{\ci{51.61}{0.06}}\,\gain{$-$1.73} & \ci{56.9}{1.7}\,\loss{$-$2.3} & \ci{35.3}{1.3}\,{\scriptsize\textcolor{gray}{$-$0.8}} & \ci{32.8}{0.3}\,\loss{$-$5.5} \\
\bottomrule
\end{tabular}

\end{table*}

A non-linear head helps single models (\cref{tab:abl_heads}). With a two-layer MLP, the last layer of each model improves beyond seed noise on 10 of the 15 model--task pairs: by 9.7--10.3 mIoU on Kuro~Siwo, 2.2--3.7 RMSE on BioMassters and 1.3--2.4 mIoU on PASTIS, and by 4.5 points for \tessera on ForestNet. It loses beyond seed noise only for \copfm on DynamicEarthNet ($-$4.0); the other four pairs are within seed noise. The gain shrinks as the input becomes richer: the BatchNorm concatenation of the last layers still gains beyond seed noise on four tasks, but by at most 3.1 mIoU (Kuro~Siwo).

For the top-$k$ router with $k$ chosen on validation, all heads read the same members, those chosen for the linear router, so the comparison isolates the effect of the head. The MLP gains on Kuro~Siwo ($+$1.7 mIoU), BioMassters ($-$1.44 RMSE) and DynamicEarthNet ($+$2.1), loses on PASTIS ($-$1.3) and is within seed noise on ForestNet ($-$1.1), the two tasks where the linear router is already among the best methods. The U-Net (EP on ForestNet) improves the router on BioMassters ($-$1.73 RMSE), falls behind on ForestNet ($-$2.3) and PASTIS ($-$5.5), and is within seed noise on Kuro~Siwo and DynamicEarthNet.

The head also changes which model dominates a task. With a linear head, the concatenation of the last layers beats every single model on Kuro~Siwo (58.8 vs.\ 55.3 mIoU for \copfm); with an MLP, \copfm alone leads clearly (65.4, against 61.6 for \dino and 60.2 for \tessera). Whether one model dominates a task therefore depends on the head as well as on the data.

\subsection{Dimension reduction and normalisation}

Reducing the members to 128 channels with a linear map does not hurt (\cref{tab:abl_reduction}): on the concatenation of the last layers, it changes the score by at most 1.3 points, within seed noise. A non-linear (MLP) reduction instead acts as a non-linear head and helps in most cases, by up to 10.3 mIoU on Kuro~Siwo. The exceptions concentrate on DynamicEarthNet, the noisiest task (standard deviations up to 4.7): \copfm loses 4.0 mIoU with a two-layer MLP, \tessera 1.9, and \dino 2.8 at native width; \copfm also loses 2.0 points on ForestNet with a one-layer MLP. Two MLP layers beat one on Kuro~Siwo for every input ($+$0.4 to $+$3.3 mIoU), while on DynamicEarthNet one layer is better for \tessera (26.1 vs.\ 20.7) and \copfm (31.7 vs.\ 27.2). Per-member BatchNorm instead of a z-score helps most when many members are concatenated: $+$5.1 mIoU on Kuro~Siwo for the last layers, and $+$17.7 for all 25 layers.

\begin{table*}[t]
\centering
\caption{\textbf{Dimension reduction and normalisation.} The first row of each block (Base) is the test score, mean $\pm$ SD over 3 seeds. Every 
row is the change in mean test score from that base when one component is changed, \gain{green} when better and \loss{red} when worse (BioMassters: RMSE, so negative is better). Linear $1{\times}1$: linear channel reduction; MLP: per-pixel $1{\times}1$ convolutions with GELU; both are followed by the same linear head. Every row has its own 16-trial search.}
\label{tab:abl_reduction}
\small
\setlength{\tabcolsep}{6pt}
\begin{tabular}{@{}lccccc@{}}
\toprule
Ablation & Kuro Siwo & BioMassters & ForestNet & DynamicEarthNet & PASTIS \\
       & mIoU $\uparrow$ & RMSE $\downarrow$ & Acc.\ $\uparrow$ & mIoU $\uparrow$ & mIoU $\uparrow$ \\
\midrule
\multicolumn{6}{@{}l}{\emph{\tessera, last layer, linear probe (base)}} \\
Base & \ci{49.9}{0.8} & \ci{55.76}{0.05} & \ci{40.8}{0.8} & \ci{22.6}{2.4} & \ci{36.8}{0.5} \\
+ one-layer MLP to 128 & \ci{56.9}{1.2}\,\gain{+7.0} & \ci{53.92}{0.04}\,\gain{$-$1.84} & \ci{46.9}{0.6}\,\gain{+6.1} & \ci{26.1}{4.4}\,\gain{+3.5} & \ci{37.8}{0.4}\,\gain{+1.0} \\
+ two-layer MLP to 128 & \ci{60.2}{0.5}\,\gain{+10.3} & \ci{53.53}{0.04}\,\gain{$-$2.23} & \ci{45.3}{0.8}\,\gain{+4.5} & \ci{20.7}{2.6}\,\loss{$-$1.9} & \textbf{\ci{38.1}{0.3}}\,\gain{+1.3} \\
+ two-layer MLP, native width (640) & \ci{57.7}{0.8}\,\gain{+7.8} & \ci{53.48}{0.08}\,\gain{$-$2.28} & \ci{45.3}{1.0}\,\gain{+4.5} & \ci{22.9}{2.2}\,\gain{+0.3} & \underline{\ci{38.0}{0.3}}\,\gain{+1.2} \\
\midrule
\multicolumn{6}{@{}l}{\emph{\copfm, last layer, linear probe (base)}} \\
Base & \ci{55.3}{0.7} & \ci{57.42}{0.02} & \ci{51.8}{1.1} & \ci{31.2}{1.8} & \ci{22.2}{0.4} \\
+ one-layer MLP to 128 & \ci{64.7}{0.2}\,\gain{+9.4} & \ci{54.24}{0.03}\,\gain{$-$3.18} & \ci{49.8}{0.4}\,\loss{$-$2.0} & \ci{31.7}{2.1}\,\gain{+0.5} & \ci{24.8}{0.3}\,\gain{+2.6} \\
+ two-layer MLP to 128 & \textbf{\ci{65.4}{0.5}}\,\gain{+10.1} & \ci{53.72}{0.08}\,\gain{$-$3.70} & \ci{52.6}{0.7}\,\gain{+0.8} & \ci{27.2}{1.2}\,\loss{$-$4.0} & \ci{24.6}{0.4}\,\gain{+2.4} \\
+ two-layer MLP, native width (768) & \underline{\ci{65.2}{0.6}}\,\gain{+9.9} & \ci{53.68}{0.04}\,\gain{$-$3.74} & \ci{51.5}{0.4}\,\loss{$-$0.3} & \ci{26.9}{1.2}\,\loss{$-$4.3} & \ci{25.3}{0.6}\,\gain{+3.1} \\
\midrule
\multicolumn{6}{@{}l}{\emph{\dino, last layer, linear probe (base)}} \\
Base & \ci{51.9}{0.9} & \ci{56.45}{0.02} & \ci{57.5}{1.8} & \ci{34.9}{1.2} & \ci{15.2}{0.4} \\
+ one-layer MLP to 128 & \ci{61.2}{0.4}\,\gain{+9.3} & \ci{53.92}{0.01}\,\gain{$-$2.53} & \ci{58.5}{1.4}\,\gain{+1.0} & \ci{35.9}{1.1}\,\gain{+1.0} & \ci{16.1}{0.4}\,\gain{+0.9} \\
+ two-layer MLP to 128 & \ci{61.6}{0.4}\,\gain{+9.7} & \ci{53.65}{0.03}\,\gain{$-$2.80} & \ci{57.9}{1.6}\,\gain{+0.4} & \ci{36.7}{1.4}\,\gain{+1.8} & \ci{16.6}{0.5}\,\gain{+1.4} \\
+ two-layer MLP, native width (1{,}024) & \ci{61.6}{0.5}\,\gain{+9.7} & \ci{53.61}{0.00}\,\gain{$-$2.84} & \underline{\ci{59.0}{0.2}}\,\gain{+1.5} & \ci{32.1}{4.7}\,\loss{$-$2.8} & \ci{17.2}{0.3}\,\gain{+2.0} \\
\midrule
\multicolumn{6}{@{}l}{\emph{Last-layer concatenation, z-score, no reduction (base)}} \\
Base & \ci{53.7}{2.7} & \ci{54.05}{0.06} & \ci{56.1}{0.5} & \ci{33.8}{1.3} & \ci{36.8}{0.9} \\
+ linear $1{\times}1$ to 128 & \ci{53.8}{3.7}\,\gain{+0.1} & \ci{54.04}{0.07}\,\gain{$-$0.01} & \ci{56.2}{0.1}\,\gain{+0.1} & \ci{32.5}{1.4}\,\loss{$-$1.3} & \ci{36.9}{0.1}\,\gain{+0.1} \\
+ linear $1{\times}1$ to 1{,}024 & \ci{52.9}{1.8}\,\loss{$-$0.8} & \ci{54.11}{0.12}\,\loss{+0.05} & \ci{56.0}{1.6}\,\loss{$-$0.2} & \ci{35.1}{0.5}\,\gain{+1.3} & \ci{36.7}{0.1}\,\loss{$-$0.1} \\
+ one-layer MLP to 128 & \ci{61.0}{1.9}\,\gain{+7.3} & \ci{52.38}{0.09}\,\gain{$-$1.67} & \ci{57.1}{0.7}\,\gain{+0.9} & \ci{34.2}{3.2}\,\gain{+0.4} & \ci{37.3}{0.2}\,\gain{+0.5} \\
+ two-layer MLP to 128 & \ci{62.1}{0.9}\,\gain{+8.4} & \underline{\ci{52.15}{0.03}}\,\gain{$-$1.90} & \ci{57.8}{0.4}\,\gain{+1.6} & \underline{\ci{37.9}{1.6}}\,\gain{+4.1} & \ci{37.7}{0.4}\,\gain{+0.9} \\
+ two-layer MLP to 1{,}024 & \ci{61.1}{1.0}\,\gain{+7.4} & \textbf{\ci{52.08}{0.04}}\,\gain{$-$1.97} & \ci{56.7}{0.3}\,\gain{+0.5} & \ci{33.6}{2.4}\,\loss{$-$0.2} & \ci{37.8}{0.2}\,\gain{+1.0} \\
z-score $\to$ BatchNorm & \ci{58.8}{1.1}\,\gain{+5.1} & \ci{54.08}{0.02}\,\loss{+0.03} & \ci{57.5}{0.1}\,\gain{+1.4} & \ci{37.0}{1.5}\,\gain{+3.2} & \ci{37.2}{0.2}\,\gain{+0.4} \\
z-score $\to$ BatchNorm, + two-layer MLP to 128 & \ci{61.9}{0.7}\,\gain{+8.1} & \ci{52.21}{0.07}\,\gain{$-$1.84} & \ci{58.2}{0.2}\,\gain{+2.1} & \textbf{\ci{38.4}{1.1}}\,\gain{+4.6} & \textbf{\ci{38.1}{0.1}}\,\gain{+1.3} \\
\midrule
\multicolumn{6}{@{}l}{\emph{All 25 layers, z-score, no reduction (base)}} \\
Base & \ci{41.6}{4.5} & \ci{54.09}{0.17} & \ci{58.3}{0.2} & \ci{34.1}{4.1} & \ci{35.7}{0.1} \\
z-score $\to$ BatchNorm & \ci{59.4}{0.9}\,\gain{+17.7} & \ci{53.74}{0.22}\,\gain{$-$0.35} & \textbf{\ci{60.1}{0.7}}\,\gain{+1.8} & \ci{34.4}{4.0}\,\gain{+0.3} & \ci{36.8}{0.4}\,\gain{+1.0} \\
\bottomrule
\end{tabular}

\end{table*}

\subsection{Top-$k$ router}
\label{sec:top-k}

The router itself (BatchNorm, gates, penalty, hard top-$k$ at every evaluation, checkpoint rule, sweep and retraining) is described in \cref{sec:supp_methods}; here we report its ablations.

\textbf{How $k$ is chosen.} \Cref{tab:main_ablation} compares $k$ chosen on validation with other ways of setting it. The oracle retrains the router at the $k$ with the best mean test score in the sweep; it shows what the router reaches when $k$ is chosen perfectly, but it is not a valid selection rule. Choosing $k$ on validation matches the oracle on four of the five tasks: with the same $k$ on BioMassters, ForestNet and PASTIS, and with the same score but a different $k$ on Kuro~Siwo (59.5 mIoU). It falls behind only on DynamicEarthNet (36.1 vs.\ 37.9 mIoU). There, the highest score comes from the same $k$ trained with the hyperparameters of the $k{=}7$ search (38.2$\pm$0.9 vs.\ 36.1$\pm$1.2 with its own search), a difference larger than the seed noise: the search at $k{=}10$ picks the hyperparameters that maximise validation, but they transfer worse to test. This is the validation-to-test gap that also affects the best single layer on DynamicEarthNet (35.8 mIoU on validation, 31.0 on test), and it points to the small validation split (100 images) rather than to the router. Learning $k$ during training does not find the right number of members: all three variants lose to $k$ chosen on validation on most tasks, by up to 5.6 mIoU on Kuro~Siwo (L0) and 9.3 on PASTIS (softmax gates), and they keep implausible subsets, such as a single member on BioMassters (L0) and all 25 on PASTIS (softmax). As these variants have no projection, part of the gap may come from dropping it.

\textbf{What the router adds when every member is kept.} At $k{=}25$ no member lies outside the top-$k$, so the penalty is zero and the router simply concatenates all 25 members, each with its own BatchNorm and gate, before the projection and the linear head. None of these components makes the probe more expressive: each gate only rescales its member, which the member's BatchNorm can already do, and the projection followed by the linear head is still a single linear map. A z-score, too, only shifts and rescales each channel, which the linear head absorbs. All rows of \cref{tab:abl_k25} except the two-layer projection are therefore the same linear probe on the 25 members, and they differ only in how it is trained. Consistently, the gates matter little: with the projection, fixing them changes the score by at most 0.5 points. The plain BatchNorm concatenation stays within 0.8 points of the router; it is the same model as ablation A, trained with the probe protocol (early stopping) instead of the router protocol (50 epochs), and the two agree within seed noise on every task except BioMassters (0.24 RMSE). The parameterisation does matter for optimisation. Replacing the BatchNorm by a fixed z-score lowers the score beyond seed noise on four of five tasks, by 17.7 mIoU on Kuro~Siwo, where the z-scored run is also the least stable across seeds (SD 4.5), and by at most 1.8 points elsewhere. Removing the projection raises the score beyond seed noise on ForestNet ($+$0.8), DynamicEarthNet ($+$4.0) and PASTIS ($+$0.7), and lowers it slightly on BioMassters ($+$0.14 RMSE); with $k$ chosen on validation, removing it changes the score by $+$0.3, $+$0.08 RMSE, $-$1.5, $+$2.0 and $-$0.3 (Kuro~Siwo to PASTIS). A two-layer projection, the only variant that adds capacity, improves on the linear one beyond seed noise on BioMassters ($-$1.44 RMSE) and PASTIS ($+$0.5 mIoU), and is within seed noise on the other three tasks. Finally, with the architecture fixed, choosing $k$ on validation instead of keeping all 25 members helps clearly only on PASTIS ($+$1.6 mIoU, beyond seed noise), where the router keeps two \tessera layers; on DynamicEarthNet ($+$1.9) and Kuro~Siwo ($-$0.6) the change is within seed noise, and on BioMassters and ForestNet the chosen $k$ is 25. Where the models are complementary, the task chooses $k$ close to 25 and matches the full concatenation, and where one model suffices, as on PASTIS, it keeps that model and improves on the full concatenation. What \ours adds is that the task decides between the two, whereas a fixed recipe, whether all members or a fixed $k$, falls behind the best single layer on at least one task.

\begin{table*}[t]
\centering
\caption{\textbf{What the router adds when every member is kept ($k{=}25$).} Base: the top-$k$ router at $k{=}25$ (per-member BatchNorm, one learned scalar gate per member, linear projection to 128, linear head), test mean $\pm$ SD over 3 seeds. Beside each score: its change from the base, \gain{green} when better and \loss{red} when worse beyond seed noise ($|\Delta|>\sqrt{\sigma_1^2+\sigma_2^2}$), grey otherwise (BioMassters: RMSE, negative is better). B: gates fixed at 1; C: no projection; A: both, which is the BatchNorm concatenation trained with the router protocol. Two-layer proj.: two layers with GELU instead of the linear projection, the only row that adds capacity. Concat.: concatenation of all 25 members with no gates and no projection, trained with the probe protocol (early stopping). Router rows train for 50 epochs without early stopping. Every row has its own search; on Kuro~Siwo, \tessera and \copfm receive each image's real acquisition date. Bold: best, underline: second best per task.}
\label{tab:abl_k25}
\small
\setlength{\tabcolsep}{6pt}
\begin{tabular}{@{}lccccc@{}}
\toprule
Ablation & Kuro Siwo & BioMassters & ForestNet & DynamicEarthNet & PASTIS \\
       & mIoU $\uparrow$ & RMSE $\downarrow$ & Acc.\ $\uparrow$ & mIoU $\uparrow$ & mIoU $\uparrow$ \\
\midrule
\multicolumn{6}{@{}l}{\emph{Router at $k{=}25$ (base: BatchNorm, learned gates, linear proj.)}} \\
Base & \underline{\ci{60.2}{0.5}} & \underline{\ci{53.34}{0.01}} & \ci{59.2}{0.3} & \ci{34.2}{3.2} & \ci{36.7}{0.1} \\
B: fixed gates & \ci{59.7}{1.0}\,{\scriptsize\textcolor{gray}{$-$0.5}} & \ci{53.41}{0.05}\,\loss{+0.07} & \ci{59.5}{0.5}\,{\scriptsize\textcolor{gray}{+0.3}} & \ci{34.2}{3.3}\,{\scriptsize\textcolor{gray}{0.0}} & \ci{36.4}{0.2}\,\loss{$-$0.3} \\
C: no proj. & \ci{59.7}{0.3}\,{\scriptsize\textcolor{gray}{$-$0.5}} & \ci{53.48}{0.11}\,\loss{+0.14} & \underline{\ci{60.0}{0.4}}\,\gain{+0.8} & \textbf{\ci{38.1}{0.8}}\,\gain{+4.0} & \textbf{\ci{37.4}{0.3}}\,\gain{+0.7} \\
A: no proj., fixed gates & \ci{59.3}{0.9}\,{\scriptsize\textcolor{gray}{$-$0.8}} & \ci{53.98}{0.04}\,\loss{+0.64} & \textbf{\ci{60.1}{0.7}}\,\gain{+0.8} & \ci{36.0}{1.1}\,{\scriptsize\textcolor{gray}{+1.9}} & \ci{36.9}{0.2}\,{\scriptsize\textcolor{gray}{+0.2}} \\
Two-layer proj. & \textbf{\ci{60.6}{2.3}}\,{\scriptsize\textcolor{gray}{+0.4}} & \textbf{\ci{51.90}{0.02}}\,\gain{$-$1.44} & \ci{58.1}{1.6}\,{\scriptsize\textcolor{gray}{$-$1.1}} & \underline{\ci{37.5}{1.0}}\,{\scriptsize\textcolor{gray}{+3.3}} & \underline{\ci{37.2}{0.1}}\,\gain{+0.5} \\
\midrule
\multicolumn{6}{@{}l}{\emph{Concatenation of all 25 members (probe protocol)}} \\
Concat., BatchNorm & \ci{59.4}{0.9}\,{\scriptsize\textcolor{gray}{$-$0.8}} & \ci{53.74}{0.22}\,\loss{+0.40} & \textbf{\ci{60.1}{0.7}}\,\gain{+0.8} & \ci{34.4}{4.0}\,{\scriptsize\textcolor{gray}{+0.3}} & \ci{36.8}{0.4}\,{\scriptsize\textcolor{gray}{+0.1}} \\
Concat., z-score & \ci{41.6}{4.5}\,\loss{$-$18.5} & \ci{54.09}{0.17}\,\loss{+0.75} & \ci{58.3}{0.2}\,\loss{$-$0.9} & \ci{34.1}{4.1}\,{\scriptsize\textcolor{gray}{$-$0.1}} & \ci{35.7}{0.1}\,\loss{$-$0.9} \\
\bottomrule
\end{tabular}
\end{table*}

\begin{figure*}[t]
\centering
\includegraphics[width=\textwidth]{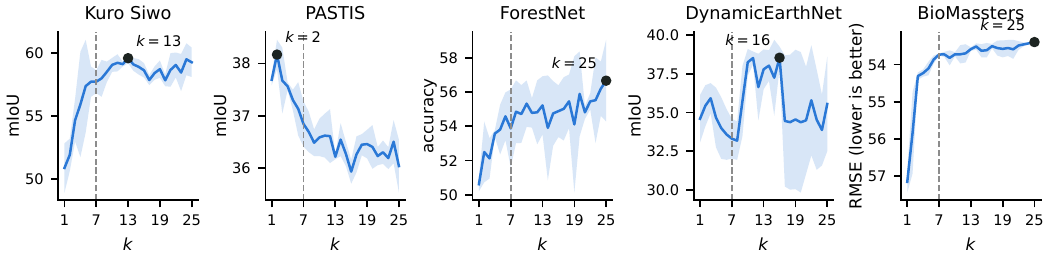}
\caption{\textbf{Router score over $k$.} Test score, mean over 3 seeds $\pm$ SD (band); the learning rate and batch size are those of the search at $k{=}7$ (dashed line) for every $k$. Dot: best mean test score. BioMassters' RMSE axis is inverted, so higher is better in every panel.}
\label{fig:router_sweep}
\end{figure*}

\textbf{Score over $k$.} With the hyperparameters of the $k{=}7$ search reused for every $k$ (\cref{fig:router_sweep}), the router's score largely follows how strongly one model leads each task. On PASTIS, led by \tessera, it peaks at $k{=}2$ and falls as members are added; on BioMassters, where the models are comparable, it keeps rising up to $k{=}25$; on Kuro~Siwo it saturates from about $k{=}11$, and on DynamicEarthNet it is unstable. ForestNet, led by \dino (58.8 for its best layer against 52.2 for \copfm and 42.7 for \tessera), is the exception: the score stays low for $k<25$ and jumps at $k{=}25$. For $k<25$, the members the router keeps always include the best single layer (D21), yet the router scores below that layer alone on both validation and test (58.2 vs.\ 59.3\% and 54.5 vs.\ 58.8\% at $k{=}6$), so the shortfall comes from training the gated, projected probe rather than from the members chosen. At $k{=}25$, the search selects a learning rate about 100 times smaller, at which the gates stay exactly uniform, and the router reduces to the concatenation of all members (59.2\%). No single fixed $k$ is close to the best on every task (\cref{fig:router_sweep}), which is why choosing $k$ on validation matters.

\begin{figure*}[t]
\centering
\includegraphics[width=\textwidth]{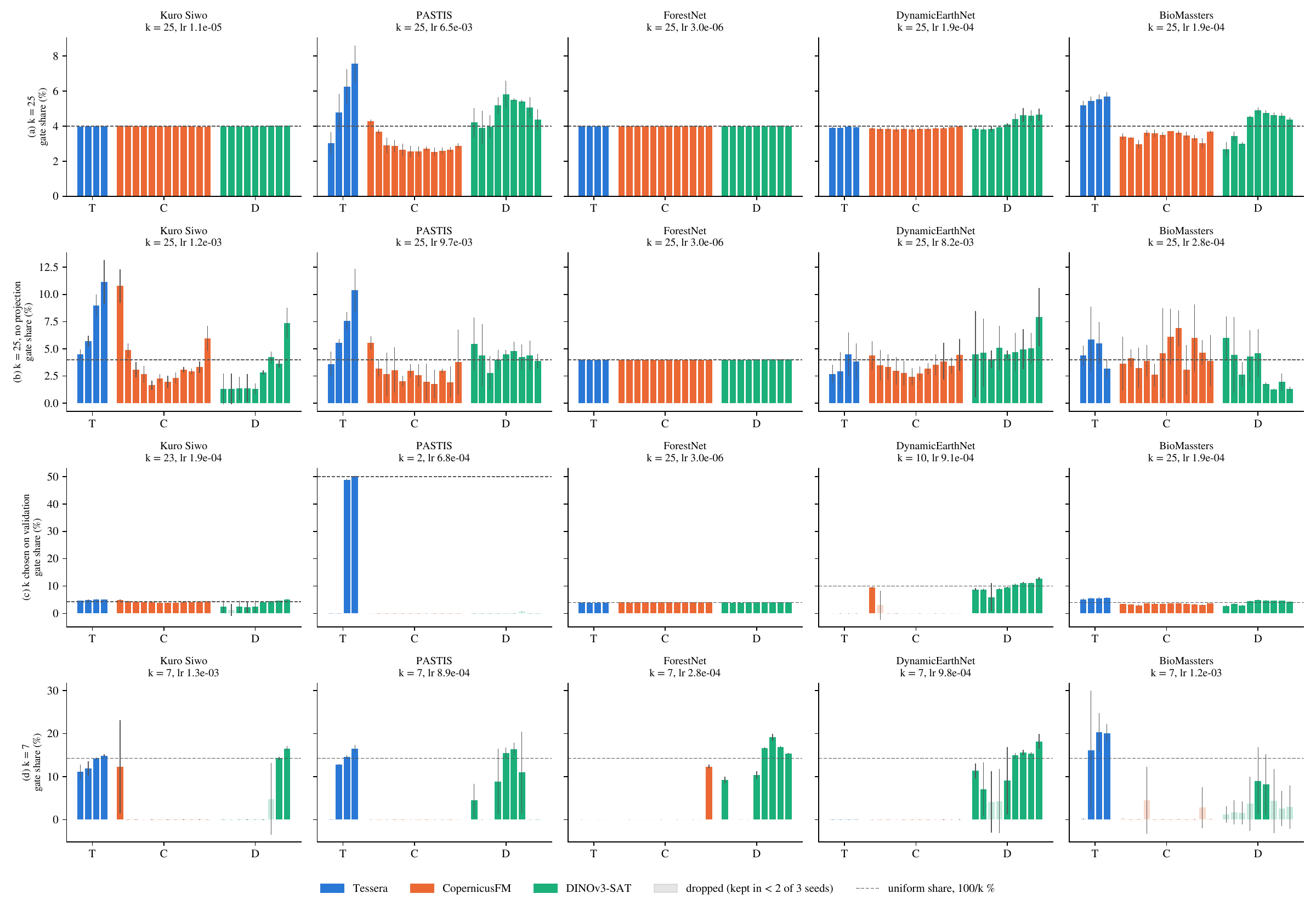}
\caption{\textbf{Router gates.} Share of each member's gate magnitude, $|w_i| / \sum_j |w_j|$, mean $\pm$ SD over 3 seeds, for \tessera (T), \copfm (C) and \dino (D) layers. (a) Router at $k{=}25$; (b) at $k{=}25$ without the projection (ablation C); (c) at the $k$ chosen on validation; (d) at $k{=}7$. Faded bars: members dropped in at least two of three seeds. Dashed line: uniform share among the $k$ kept members, $100/k\,\%$. The learning rate chosen by the search is shown above each panel.}
\label{fig:router_gates}
\end{figure*}

\textbf{Gates.} \Cref{fig:router_gates} shows each member's share of the gate mass. At $k{=}25$ the penalty is zero, so the gates are trained by the task loss alone, and how far they move follows the learning rate the search selects. With the projection (panel a), they stay exactly uniform on Kuro~Siwo and ForestNet, where the search selects very small learning rates ($1.1{\times}10^{-5}$ and $3.0{\times}10^{-6}$), and deviate most on PASTIS (2.5--7.5\%, learning rate $6.5{\times}10^{-3}$). Without the projection (panel b), the search selects larger learning rates on most tasks (\eg $1.2{\times}10^{-3}$ on Kuro~Siwo) and the gates move further, up to about 11\%; on ForestNet the learning rate stays at $3.0{\times}10^{-6}$ and the gates stay uniform. This movement does not track performance: the gates move most on Kuro~Siwo, where removing the projection changes the score within seed noise, and not at all on ForestNet, where removing it raises the score. When the router has to select (panels c, d), the gates concentrate on few members, mostly of the leading model: on PASTIS, T2 and T3 take half of the gate mass each, and on DynamicEarthNet the late \dino layers take the largest shares, with one \copfm layer. At $k{=}7$, ForestNet keeps the late \dino layers and BioMassters mostly \tessera, but Kuro~Siwo keeps all four \tessera layers and a single \copfm layer, although \copfm leads there. On Kuro~Siwo, the twelve \copfm layers are nearly identical (mean pairwise CKA 1.00, \cref{sec:supp_cka}), so a single \copfm layer carries almost all their information, which may explain why the router at $k{=}7$ keeps only one of them. On ForestNet, the members the router keeps at small $k$ include the best single layer (D21), so its low score there comes from training rather than from the members chosen (see the score over $k$ above); greedy forward selection, which trains each candidate combination, reaches the best ForestNet accuracy (60.5\%) with four members spread across the two strongest models (C6, C9, D3, D21).

\section{Cost}
\label{sec:supp_costs}

Every training is a linear probe on cached features; the backbones are run once, to extract the features. Each configuration uses 16 search trials and 3 seeds, \ie 19 trainings. Top-$k$ by probe trains 25 single-member configurations, which the reference also needs, and up to one configuration per $k\in\{1,\dots,24\}$: up to about 930 trainings per task. The top-$k$ router with $k$ chosen on validation trains one search at $k{=}7$, 25 values of $k$ with 3 seeds each, and one retraining with its own search at $k^\star$: about 110 trainings per task. The router sweep took 17.9, 28.9, 1.3, 6.2 and 1.8 GPU-hours on Kuro Siwo, BioMassters, ForestNet, DynamicEarthNet and PASTIS (about 56 GPU-hours in total, on RTX Pro 6000 GPUs and A100 MIG slices), excluding feature extraction and the retraining at $k^\star$.

\section{Additional results}
\label{sec:supp_additional}

\subsection{Selected members and seeds}
\label{sec:supp_seeds}

For the top-$k$ router, every seed trains its own gates and can keep different members. In the selection figure of the main paper, each router row shows the $k$ members kept by most seeds; ties are broken by the seed with the best validation score (lowest RMSE on BioMassters), then by the mean gate share. The selections are stable across seeds. With $k$ chosen on validation, all three seeds keep exactly T2 and T3 on PASTIS; on DynamicEarthNet, two seeds keep the same ten members (C0 and all \dino layers), and the third swaps D6 for C1; on Kuro~Siwo, every seed keeps all \tessera and \copfm layers and differs only in which two \dino layers it drops (D0 and D3, D3 and D6, or D9 and D12); on BioMassters and ForestNet, $k{=}25$ keeps every member.

\subsection{Similarity between members}
\label{sec:supp_cka}

\begin{figure*}[t]
\centering
\includegraphics[width=\textwidth]{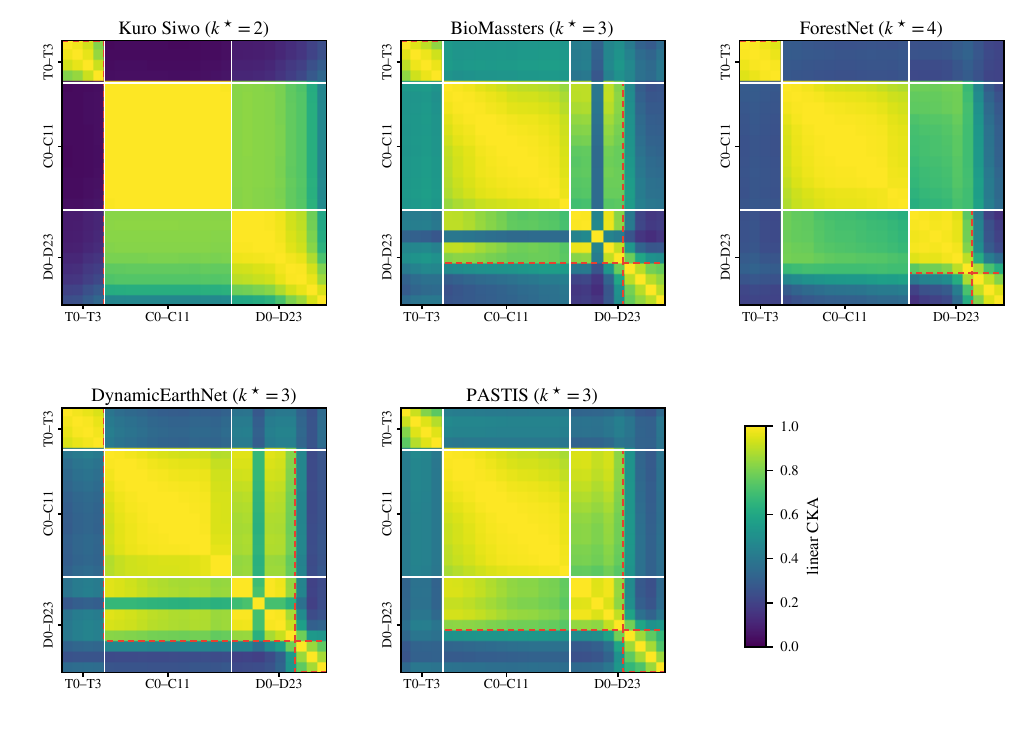}
\caption{\textbf{Linear CKA between the 25 members}, on 6{,}000 training tokens of each task, each member standardised with training statistics. White lines separate the models. Dashed boxes: spectral clusters of the CKA matrix with $k^\star$ from the silhouette score; CKA medoids compute CKA on 100{,}000 tokens, so values and cluster borders can differ slightly from those used for selection. Clusters largely follow the models, with the early \dino layers joining \copfm.}
\label{fig:supp_cka}
\end{figure*}

\Cref{fig:supp_cka} shows linear CKA between all members. Within a model, layers are highly similar: the four \tessera layers and, even more, the twelve \copfm layers, which are nearly interchangeable across depth. \dino splits into early layers, which resemble \copfm, and late layers, which differ from all other members. \tessera is the most distinct model on every task, and on Kuro~Siwo it is almost orthogonal to all other members. The spectral clusters therefore largely follow the models, and CKA medoids, which keep one member per cluster, keep a single member of each redundant block. This explains why similarity-based selection fails where useful members are redundant. Conversely, task-driven rules keep redundant members when they help: the members they keep are often more similar to each other than random members of the same number, such as most \copfm layers on Kuro~Siwo (mean CKA 0.84--0.91 against 0.64 for random subsets) or T2 and T3 on PASTIS (0.96), while CKA medoids keep the least redundant combinations and gain the least.

\subsection{Worst case per family}
\label{sec:supp_comp}

\begin{figure*}[t]
\centering
\includegraphics[width=\textwidth]{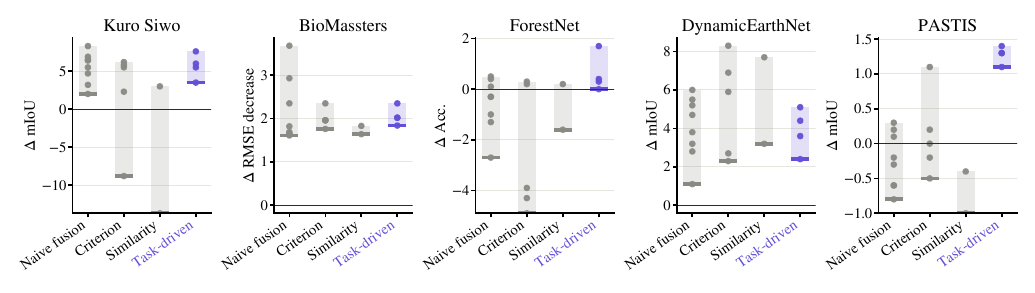}
\caption{\textbf{Reliability of each family.} Change of each method's test score from the best single layer (dots; BioMassters: RMSE decrease, so higher is better), grouped by family; bar: range, thick line: the family's worst method. Differences compare test means, as in the main table.}
\label{fig:supp_comp}
\end{figure*}

\Cref{fig:supp_comp} summarises the main table by family: for each task, the change of every method from the best single layer and the family's worst method showing the reliability of each family. Only task-driven selection never falls below the best single layer; every other family falls below it on at least one task, on Kuro~Siwo (criterion-based $-$8.8, similarity-based $-$13.7), ForestNet (naive fusion $-$2.7, criterion-based $-$4.9, similarity-based $-$1.6) or PASTIS (all three).

\subsection{Best last layer as reference}
\label{sec:supp_lastref}

The main paper uses the best single layer on validation as reference. With the best last layer instead, also chosen on validation (D23 on Kuro~Siwo, ForestNet and DynamicEarthNet; T3 on BioMassters and PASTIS; 51.9, 55.76, 57.5, 34.9 and 36.8), the reference is easier on ForestNet ($-$1.3) and harder on DynamicEarthNet ($+$3.9). Top-$k$ by probe and the top-$k$ router still match or exceed it on all five tasks, as does models concatenation with BatchNorm. Greedy forward and group lasso fall just short of it on DynamicEarthNet (33.4 and 34.6 vs.\ 34.9, within seed noise), and the router's gain there shrinks to 1.2 mIoU, within noise. The conclusions on the two strongest instances therefore do not depend on which layer serves as reference.
   % co-authors' working notes (dataset specifics, embedding extraction); prints the supplementary title
% \input{sec/supp}      % v1: workshop appendix figures (computed on the workshop features)
% \input{sec/supp_v2}   % v2 supplementary
%\input{sec/supp_v3}   % v3 supplementary

\end{document}